\pdfoutput=1
\documentclass[letterpaper]{article} 
\usepackage{aaai2027}  
\usepackage[hyphens]{url}  
\usepackage{graphicx} 
\usepackage{natbib}  
\usepackage{caption} 
\usepackage{amsmath}
\usepackage{amssymb}
\usepackage{algorithm}
\usepackage{algorithmic}

\usepackage{newfloat}
\usepackage{listings}
\DeclareCaptionStyle{ruled}{labelfont=normalfont,labelsep=colon,strut=off} 
\floatstyle{ruled}
\newfloat{listing}{tb}{lst}{}
\floatname{listing}{Listing}

\usepackage{booktabs}
\usepackage{tabularx}

\title{HopAlign: Test-Time Alignment of Intermediate Executions with Question Structure for Multi-Hop Question Answering}
\author{
    Wentao Deng\textsuperscript{\rm 1}\thanks{These authors contributed equally.},
    Zhenyun Deng\textsuperscript{\rm 2}\footnotemark[1],
    Shiyin Deng\textsuperscript{\rm 1},
    Haoqiu Zeng\textsuperscript{\rm 1},\\
    Wolfgang Mayer\textsuperscript{\rm 3},
    Can Cheng\textsuperscript{\rm 4},
    Debo Cheng\textsuperscript{\rm 2}\thanks{Corresponding authors.},
    Zaiwen Feng\textsuperscript{\rm 1}\footnotemark[2]
}
\affiliations{
    \textsuperscript{\rm 1}College of Informatics, Huazhong Agricultural University, Wuhan, China\\
    \textsuperscript{\rm 2}Hainan University, Haikou, China\\
    \textsuperscript{\rm 3}Adelaide University, Adelaide, Australia\\
    \textsuperscript{\rm 4}Hubei University, Wuhan, China\\
    dengwt24@webmail.hzau.edu.cn, Zaiwen.Feng@mail.hzau.edu.cn
}

\begin{document}

\maketitle

\begin{abstract}
Multi-hop question answering (MHQA) requires a sequence of dependent retrieval and reasoning decisions. However, an intermediate execution may correctly answer its query using retrieved evidence yet still fail to advance the overall reasoning toward answering the original question. To address this execution gap, we propose HopAlign, a test-time execution optimization framework that aligns intermediate executions with question-derived structure in MHQA. Each execution comprises a reasoning intent, an executable query, retrieved evidence, and an intermediate answer. Based on the information resolved so far, HopAlign activates an unresolved structural requirement derived from the input question. At each hop, it ranks retrieval-grounded candidates with a history-aware reward model. It then combines the highest- and lowest-scoring executions as a contrastive pair with the active requirement to diagnose what the highest-scoring execution fails to establish. The resulting textual feedback guides revision before reasoning advances to the next hop. Experiments across three MHQA benchmarks and two LLM backbones demonstrate consistent gains in final-answer performance. Execution-level analyses further show higher joint query--evidence--answer validity and a lower execution-gap rate.
\end{abstract}

\begin{links}
    \link{Code}{https://github.com/hzau-is-lab/HopAlign}
\end{links}

\section{Introduction}
\label{sec:introduction}

Multi-hop question answering (MHQA) requires models to coordinate evidence retrieval and intermediate reasoning across multiple dependent steps~\citep{trivedi2022musique,mavi2024multi}. Unlike single-hop question answering, where an answer can often be obtained from a directly retrieved fact, MHQA requires reasoning over dependencies among entities, events, relations, and attributes. A reliable MHQA system must therefore do more than retrieve relevant evidence or produce plausible intermediate answers: each intermediate execution must also advance reasoning toward answering the original question~\citep{wei2026thinking}.

\begin{figure}[t]
    \centering
    \includegraphics[width=\linewidth]{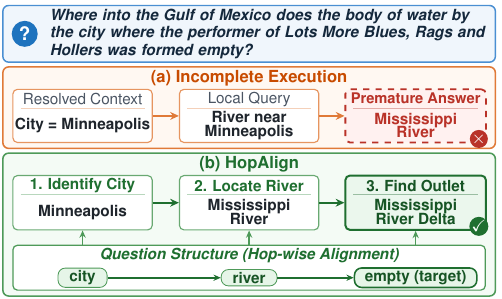}
    \caption{
    Execution gap in MHQA.
    (a) A locally valid execution yields a premature answer without reaching the outlet.
    (b) HopAlign activates the unresolved outlet requirement, aligns execution, and returns ``Mississippi River Delta.''
    }
    \label{fig:challenge}
\end{figure}

Existing approaches improve different aspects of multi-hop reasoning. Decompose-then-solve methods turn complex questions into sequential sub-questions~\citep{min2019multi,deng2022interpretable}, while retrieval-augmented methods use the current reasoning context to acquire additional evidence~\citep{lewis2020retrieval,zhu2025mitigating}. Recent systems further employ structured planning~\citep{chen2026logicrag}, adaptive task-state management~\citep{zhu2026reap}, or process-level evaluation~\citep{wang2026dprm,wei2026thinking}. These methods improve planning, retrieval, and intermediate-step evaluation, but do not explicitly determine whether a locally correct and evidence-supported execution advances reasoning toward answering the original question.

This distinction is important for test-time refinement, which iteratively improves LLM outputs through natural-language feedback without updating model parameters~\citep{madaan2023selfrefine,li2025testtime}. In MHQA, refinement needs a question-specific target that identifies what the current execution must resolve. Otherwise, textual feedback may improve local execution quality without advancing reasoning toward answering the original question.

We define the \emph{execution gap} as the mismatch between local execution validity and progress toward answering the original question: an execution may be locally correct and evidence-supported without advancing reasoning. An execution comprises a reasoning intent, an executable query, retrieved evidence, and an intermediate answer. As illustrated in Figure~\ref{fig:challenge}, consider the question ``Where into the Gulf of Mexico does the body of water by the city where the performer of \textit{Lots More Blues, Rags and Hollers} was formed empty?'' Suppose the accumulated context has identified the formation city as ``Minneapolis.'' A model may query which river is near Minneapolis and return ``Mississippi River'' from supporting evidence as a premature answer. Although locally correct and evidence-supported, this incomplete execution stops at an intermediate entity without advancing toward the requested emptying location. An intermediate execution should therefore be evaluated not only by its local correctness, but also by whether it advances reasoning toward answering the original question. Operationally, this means checking the execution against the next unresolved relation in the question structure.

To address this challenge, we propose HopAlign, a test-time execution optimization framework that aligns intermediate executions with question-derived structure. HopAlign converts the semantic dependencies of the question into relation-centered structural requirements and dynamically activates an unresolved structural requirement according to the information resolved so far. The active requirement serves a dual role: it specifies what the current hop must resolve and provides the criterion for determining whether the complete retrieval-grounded execution advances the overall reasoning toward answering the original question. HopAlign generates and ranks retrieval-grounded candidates, combines the highest- and lowest-scoring executions with the active requirement to diagnose what the highest-scoring execution fails to establish, and revises it through textual feedback before reasoning advances to the next hop. In summary, our contributions are threefold:

\begin{itemize}
    \item We characterize the \emph{execution gap} in MHQA: an intermediate execution may be locally correct and evidence-supported yet fail to advance the overall reasoning toward answering the original question.

    \item We propose HopAlign, a test-time execution optimization framework that aligns intermediate executions with question-derived structure. At each hop, it activates an unresolved structural requirement based on the information resolved so far and uses it as the criterion for diagnosing and revising retrieval-grounded executions.

    \item Experiments across three MHQA benchmarks and two LLM backbones demonstrate consistent improvements in final-answer performance, while execution-level analyses show a reduced execution gap.
\end{itemize}

\section{Related Work}

\noindent\textbf{Multi-Hop Planning and Retrieval.}
MHQA methods coordinate dependent retrieval and reasoning decisions. Earlier approaches decompose complex questions into simpler sub-questions~\citep{min2019multi,deng2022interpretable}, while Chain-of-Thought and ReAct make intermediate reasoning or retrieval actions explicit~\citep{wei2022chain,yao2023react}. Retrieval-augmented generation further grounds these decisions in external evidence~\citep{lewis2020retrieval,zhu2025mitigating}. Recent methods introduce more explicit organization into multi-step reasoning. LogicRAG constructs a query-dependent graph to schedule subproblems~\citep{chen2026logicrag}, REAP maintains structured sub-tasks and facts to adapt its plan to the current task state~\citep{zhu2026reap}, and PDRR represents complex knowledge-base questions as structured triples for retrieval and reasoning~\citep{zhu2026beyond}. HopAlign instead uses question-derived structure as an execution criterion: at each hop, the active structural requirement determines whether a retrieval-grounded execution advances reasoning toward answering the original question.

\noindent\textbf{Question Structure and Intermediate-Step Evaluation.}
Structured representations expose entities, semantic roles, and dependencies that support compositional reasoning. AMR represents these elements as a semantic graph~\citep{banarescu2013abstract} and has been used for interpretable question decomposition in MHQA~\citep{deng2022interpretable}. Process-level methods provide complementary supervision for intermediate reasoning. DPRM learns step-level rewards for textual and knowledge-graph reasoning under structural and consistency constraints~\citep{wang2026dprm}, while Bi-RAR evaluates intermediate steps in forward and backward directions according to their information completeness~\citep{wei2026thinking}. HopAlign connects these two lines of work by using the information resolved so far to activate the next unresolved structural requirement and evaluate whether the complete retrieval-grounded execution satisfies it.

\noindent\textbf{Test-Time Refinement and Optimization.}
Test-time refinement improves LLM outputs through feedback without updating model parameters. Self-Refine alternates between model-generated feedback and revision~\citep{madaan2023selfrefine}, TextGrad propagates natural-language feedback through compound AI systems~\citep{yuksekgonul2025optimizing}, and test-time preference optimization converts reward differences into textual critiques~\citep{li2025testtime}. In MHQA, SiGIR uses self-critique to guide iterative reasoning~\citep{chu2025selfcritique}, while RISE improves reasoning through iterative self-exploration~\citep{he2025rise}. These methods demonstrate the value of feedback-based refinement. HopAlign instead conditions diagnosis and revision on the active structural requirement, directing feedback toward what the current execution must resolve before reasoning advances.

\begin{figure*}[t]
\centering
    \includegraphics[width=\textwidth]{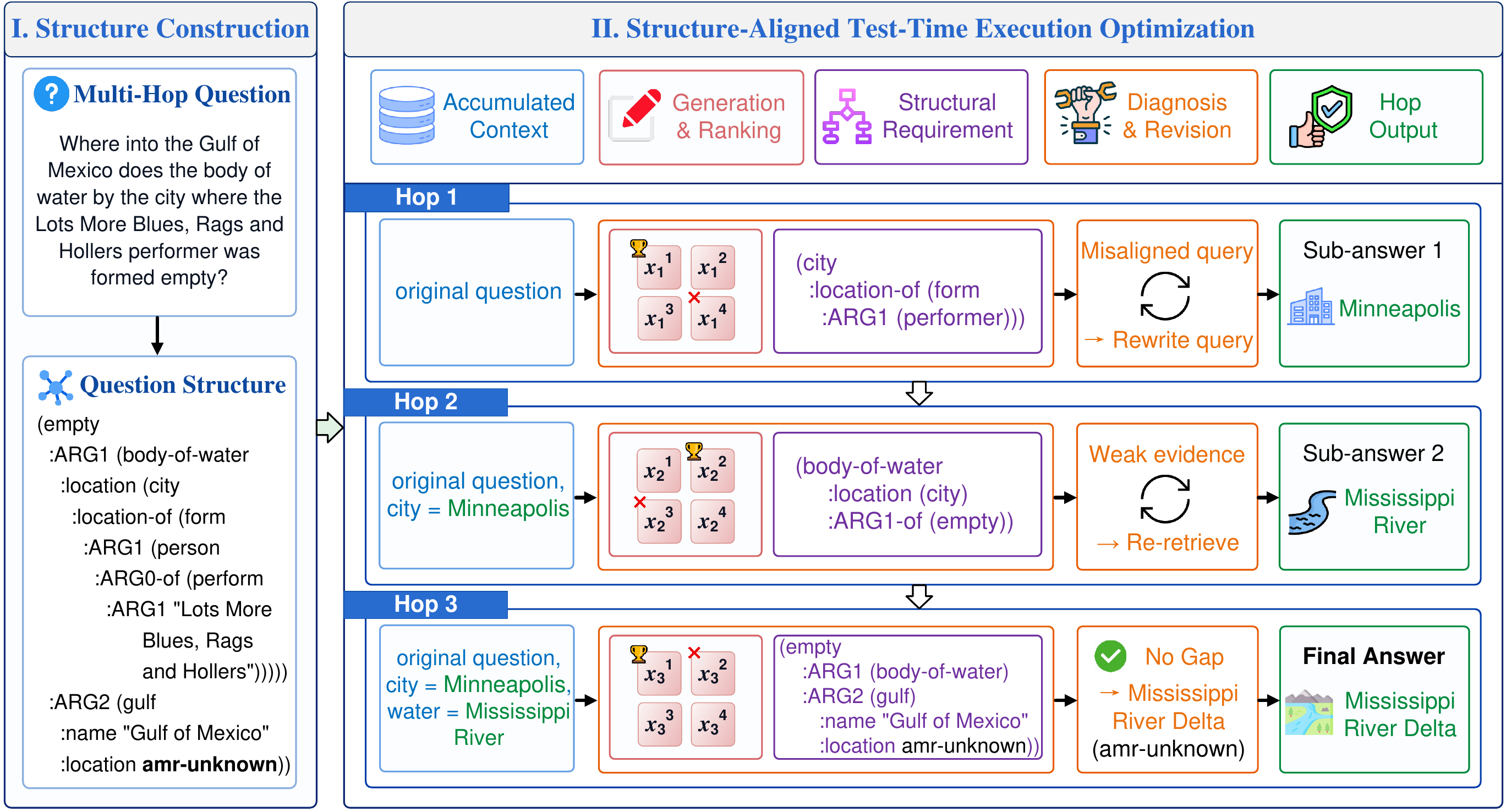}
    \caption{
    Overview of HopAlign with an illustrative multi-hop example.
    HopAlign constructs a question structure to guide intermediate executions.
    At each hop, it generates and ranks retrieval-grounded candidates from the accumulated context, activates an unresolved structural requirement from resolved information, and pairs the highest- and lowest-scoring executions to diagnose and revise the top execution via textual feedback under that fixed requirement before advancing.
    }
\label{fig:framework}
\end{figure*}

\section{Method}
\label{sec:method}

HopAlign aligns intermediate executions with question-derived structure at test time, as shown in Figure~\ref{fig:framework}. At each hop, it generates and ranks retrieval-grounded candidates from the accumulated context. It then activates an unresolved structural requirement to diagnose and revise the highest-scoring execution before reasoning advances.

\subsection{Problem Formulation}
\label{sec:problem_formulation}

Given a multi-hop question $Q$, the goal is to derive its final answer through evidence-grounded intermediate executions. At hop $t$, HopAlign maintains two states. The accumulated reasoning context $H_t$ contains $Q$ and the executions from previous hops, while the binding state $B_t$ records the slot--value assignments resolved so far.

Conditioned on $H_t$, the LLM constructs a set of $K$ candidate executions:
\begin{equation}
\mathcal{X}_t
=
\left\{
x_t^i=(r_t^i,q_t^i,e_t^i,a_t^i)
\right\}_{i=1}^{K},
\label{eq:execution}
\end{equation}
where $r_t^i$ is the reasoning intent, or the semantic objective of the current step; $q_t^i$ is the executable retrieval query that implements this intent; $e_t^i$ is the supporting evidence from the retrieved passages; and $a_t^i$ is the evidence-grounded intermediate answer. For example, after resolving the city as ``Minneapolis,'' the intent may be ``identify the nearby body of water,'' instantiated by the query ``river near Minneapolis.''

The accumulated context $H_t$ conditions candidate generation and history-aware ranking. The bindings in $B_t$ determine the active structural requirement. This requirement is introduced after candidate ranking and guides diagnosis and revision of the highest-scoring execution.

\subsection{Question Structure Construction}
\label{sec:question_structure_construction}

We use SPRING, an AMR parser~\citep{bevilacqua2021one}, to parse the input question $Q$ into a semantic graph $G_Q$. Its concept nodes represent entities and events, while labeled semantic-role edges represent their argument dependencies. The \texttt{amr-unknown} node marks the unknown answer concept and defines the final answer slot $v_{\mathrm{ans}}$, whose resolution terminates inference.

HopAlign deterministically converts the relevant dependencies in $G_Q$ into relation-centered structural requirements:
\begin{equation}
\mathcal{C}_Q
=
\left\{
c_j=(\mathcal{P}_j,\rho_j,v_j)
\right\}_{j=1}^{N},
\label{eq:requirements}
\end{equation}
where $\mathcal{P}_j$ contains the prerequisite slots that must be bound before $c_j$ becomes ready, $\rho_j$ is the semantic relation to establish, and $v_j$ is the target slot to resolve. The requirements form a dependency structure in which resolving one target may activate downstream requirements.

The initial binding state $B_1$ contains entities and constants grounded directly in the input question. At hop $t$, a requirement is ready when all of its prerequisite slots have been bound but its target slot remains unresolved. The ready requirements form the structural frontier:
\begin{equation}
\mathcal{F}_t = \{c_j\in\mathcal{C}_Q : \mathcal{P}_j\subseteq\mathrm{dom}(B_t),\; v_j\notin\mathrm{dom}(B_t)\},
\label{eq:frontier}
\end{equation}

Among the ready requirements, HopAlign activates the requirement whose target is closest to the final answer slot:
\begin{equation}
c_t
=
\arg\min_{c_j\in\mathcal{F}_t}
d_Q(v_j,v_{\mathrm{ans}}),
\label{eq:activate}
\end{equation}
where $d_Q(v_j,v_{\mathrm{ans}})$ is the shortest directed dependency-path distance from $v_j$ to the final answer slot in the dependency structure defined by $\mathcal{C}_Q$. Ties follow the deterministic order produced during requirement extraction. Because the ready set changes with $B_t$, activation depends on the information resolved so far rather than on a precomputed execution order.

For example, after the formation city is resolved as ``Minneapolis,'' the requirement connecting that city to a nearby body of water becomes ready. Once ``Mississippi River'' is bound to its target slot, the downstream requirement for the river's emptying location becomes ready.

\subsection{Structure-Aligned Test-Time Execution Optimization}
\label{sec:structure_aligned_tto}

At each hop, HopAlign performs three operations: (1) candidate generation and ranking, (2) structure-aligned execution diagnosis, and (3) feedback-guided execution update.

\paragraph{Candidate Generation and Ranking.}

Conditioned on $H_t$, the LLM generates $K$ candidate reasoning-intent/query pairs. Each query is sent to the retrieval tool to obtain relevant passages. The model then selects supporting evidence and extracts an intermediate answer, producing the candidate executions in Eq.~\ref{eq:execution}.

A history-aware reward model (RM) assigns a utility score to each candidate:
\begin{equation}
s_t^i
=
R_{\theta}(H_t,q_t^i,e_t^i,a_t^i),
\label{eq:reward}
\end{equation}
where $R_{\theta}$ estimates the utility of the query--evidence--answer triple as the next step given $H_t$. The RM does not score the reasoning intent; HopAlign evaluates it during the subsequent structure-aligned diagnosis.

The RM is trained once using pairwise preferences constructed from exploratory rollouts generated by GPT-4.1 for 2,000 randomly sampled training questions from each of HotpotQA~\citep{yang2018hotpotqa} and 2WikiMultiHopQA~\citep{ho2020constructing}. For candidates sharing the same history $H_t$, we prefer the candidate whose sampled continuations more frequently yield a final answer that matches the gold final answer under normalized exact match. The frozen RM ranks $\mathcal{X}_t$ by $\{s_t^i\}_{i=1}^{K}$; HopAlign refines $x_t^+$ and uses $x_t^-$ solely as a contrastive reference in the initial diagnosis.

\paragraph{Structure-Aligned Execution Diagnosis.}

After candidate ranking, HopAlign activates a structural requirement $c_t=(\mathcal{P}_t,\rho_t,v_t)$ using Eq.~\ref{eq:activate}. The requirement specifies the prerequisite values, the relation to establish, and the target slot to resolve. The active requirement remains fixed throughout refinement at hop $t$, providing a consistent criterion for evaluating every revised execution.

HopAlign first performs a contrastive diagnosis and then directly reassesses each revised execution:
\begin{equation}
\begin{aligned}
D_t^{(0)}
&=
\mathrm{Diagnose}(H_t,c_t,x_t^+,x_t^-),\\
D_t^{(\tau)}
&=
\mathrm{Diagnose}(H_t,c_t,\tilde{x}_t^{(\tau)}),
\qquad \tau\geq1.
\end{aligned}
\label{eq:diagnosis}
\end{equation}
The initial diagnosis combines $x_t^+$ and $x_t^-$ with the active requirement to identify what $x_t^+$ fails to establish. After each update, the revised execution is reassessed directly against the unchanged requirement without $x_t^-$.

Each diagnosis returns a binary verdict and a natural-language rationale. When a gap remains, it also identifies one or more gap types drawn from
\{\textsc{Intent}, \textsc{Query}, \textsc{Evidence}, \textsc{Answer}\};
multiple types may co-occur when an error affects several execution components. The diagnosis returns \textsc{NoGap} when the reasoning intent and query address the active requirement, the evidence supports it, and the intermediate answer provides a valid value for the target slot.

\paragraph{Feedback-Guided Execution Update.}

Refinement starts from $\tilde{x}_t^{(0)}=x_t^+$. When the diagnosis identifies a gap, the LLM converts the gap types and rationale into actionable feedback conditioned on $H_t$, $c_t$, and the current execution.

The diagnosed gap determines the update. Intent- or query-level feedback revises the retrieval objective and executable query, followed by a new retrieval call. Evidence-level feedback keeps the intent and query unchanged and expands the retrieval window. Answer-level feedback re-extracts the intermediate answer from the evidence. When multiple gaps are identified, HopAlign updates the affected components in dependency order so that the evidence and answer remain consistent with a revised query.

After each update, the revised execution is reassessed against the unchanged active requirement using the second line of Eq.~\ref{eq:diagnosis}. Refinement stops early upon \textsc{NoGap}. Otherwise, HopAlign performs up to $T$ update rounds and uses the final revised execution as the hop output. Thus, \textsc{NoGap} is an early-stopping signal rather than a hard acceptance criterion.

The hop output is appended to $H_t$, and its intermediate answer is bound to the target slot $v_t$ in $B_t$. This update may activate a downstream structural requirement. Inference continues until the final answer slot is resolved or the maximum hop budget $M$ is reached. If no requirement is ready, or if the hop budget is exhausted first, HopAlign returns the most recent intermediate answer.

\begin{table*}[t]
\centering
\small
\setlength{\tabcolsep}{2.2pt}
\begin{tabular*}{\linewidth}{@{\extracolsep{\fill}}l ccc ccc ccc}
\toprule
\textbf{Method} &
\multicolumn{3}{c}{\textbf{HotpotQA}} &
\multicolumn{3}{c}{\textbf{MuSiQue}} &
\multicolumn{3}{c}{\textbf{2WikiQA}} \\
\cmidrule(lr){2-4} \cmidrule(lr){5-7} \cmidrule(lr){8-10}
& \textbf{EM} & \textbf{F1} & \textbf{Acc$^{\dagger}$}
& \textbf{EM} & \textbf{F1} & \textbf{Acc$^{\dagger}$}
& \textbf{EM} & \textbf{F1} & \textbf{Acc$^\dagger$} \\
\midrule
\multicolumn{10}{c}{\emph{Qwen2.5-32B-Instruct}} \\
\midrule
I/O       & 17.9 & 23.6 & 25.1 &  2.2 &  4.8 &  4.2 & 13.6 & 14.3 & 14.3 \\
CoT       & 23.3 & 31.4 & 32.8 &  5.8 & 11.5 &  9.8 & 22.6 & 25.3 & 25.1 \\
ReAct     & 53.1 & 68.4 & 72.1 & 28.3 & 40.8 & 40.9 & \underline{65.5} & 73.8 & 73.9 \\
DualRAG   & 51.3 & 66.6 & 70.5 & 28.2 & 37.8 & 38.4 & 54.7 & 61.4 & 63.5 \\
ChainRAG  & 48.7 & 65.4 & 69.9 & 27.1 & 40.6 & 42.1 & 53.4 & 62.4 & 63.0 \\
QDRAG     & 58.2 & 72.5 & 76.0 & 32.9 & 41.8 & 43.8 & 63.6 & 72.2 & 74.6 \\
LogicRAG  & 57.6 & 72.3 & 75.0 & 33.3 & 43.3 & 44.9 & 64.7 & 74.4 & 75.7 \\
SiGIR     & 50.4 & 65.4 & 69.0 & 32.7 & 42.6 & 44.3 & 47.7 & 55.6 & 57.9 \\
REAP      & \underline{59.0} & \underline{73.5} & \underline{76.2} & \underline{34.1} & \underline{44.4} & \underline{46.1} & 65.3 & \underline{75.0} & \underline{76.8} \\
\textbf{HopAlign} & \textbf{61.2}$^{*}$ & \textbf{76.2}$^{*}$ & \textbf{78.2}$^{*}$ & \textbf{37.0}$^{*}$ & \textbf{48.7}$^{*}$ & \textbf{50.3}$^{*}$ & \textbf{66.4}$^{*}$ & \textbf{77.7}$^{*}$ & \textbf{78.6}$^{*}$ \\
\midrule
\multicolumn{10}{c}{\emph{Qwen3-8B}} \\
\midrule
I/O       &  5.0 &  7.6 & 10.1 &  0.4 &  1.0 &  7.1 &  1.0 &  1.1 &  2.2 \\
CoT       & 19.6 & 28.2 & 27.0 &  3.7 & 10.2 &  9.7 & 21.3 & 25.2 & 23.2 \\
ReAct     & 41.9 & 54.9 & 54.8 & 16.8 & 26.7 & 22.8 & 42.1 & 49.1 & 46.3 \\
DualRAG   & 44.2 & 56.5 & 54.5 & 19.0 & 27.0 & 23.4 & 37.4 & 46.3 & 39.2 \\
ChainRAG  & 31.6 & 50.2 & 53.2 & 15.6 & 30.1 & 36.1 & 21.2 & 36.4 & 42.8 \\
QDRAG     & 49.2 & 63.3 & 64.7 & \underline{28.3} & \underline{36.7} & 35.2 & 39.1 & 45.9 & 48.9 \\
LogicRAG  & 48.6 & 62.5 & 63.8 & 27.5 & 35.7 & 36.4 & 45.9 & 53.2 & 54.7 \\
SiGIR     & 48.3 & 62.2 & 62.3 & 26.2 & 35.1 & 33.5 & 35.2 & 42.8 & 40.2 \\
REAP      & \underline{49.8} & \underline{64.0} & \underline{65.5} & 28.1 & 36.4 & \underline{37.2} & \underline{47.6} & \underline{55.5} & \underline{56.6} \\
\textbf{HopAlign} & \textbf{51.2}$^{*}$ & \textbf{66.8}$^{*}$ & \textbf{68.3}$^{*}$ & \textbf{31.5}$^{*}$ & \textbf{38.9}$^{*}$ & \textbf{39.4}$^{*}$ & \textbf{51.6}$^{*}$ & \textbf{59.3}$^{*}$ & \textbf{60.3}$^{*}$ \\
\bottomrule
\end{tabular*}
\caption{
Main results on three MHQA benchmarks with two LLM backbones, reported as the mean of three independent runs.
Best and second-best results are bolded and underlined, respectively; $^{*}$ denotes a statistically significant gain over the strongest rerun baseline for the same metric and setting under a two-sided paired bootstrap test ($p<0.05$).
}
\label{tab:main_result}
\end{table*}

\begin{figure*}[t]
    \centering
    \includegraphics[width=0.31\linewidth]{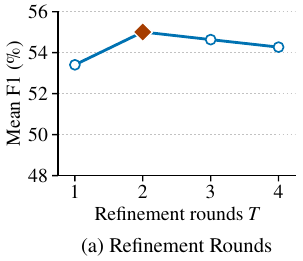}
    \hfill
    \includegraphics[width=0.31\linewidth]{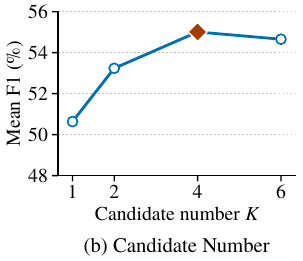}
    \hfill
    \includegraphics[width=0.31\linewidth]{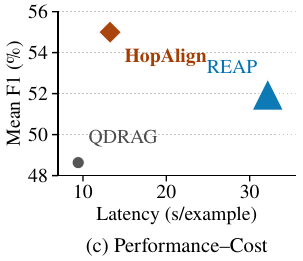}
    \caption{Test-time budget and efficiency analysis using Qwen3-8B, averaged across the three benchmarks. Panels (a) and (b) report mean F1 as the refinement budget $T$ and number of candidates $K$ vary; filled diamonds denote the default settings. Panel (c) plots mean F1 against mean end-to-end latency, with marker area proportional to mean total token usage.}
    \label{fig:sensitivity}
\end{figure*}

\section{Experiments}

\subsection{Experimental Setup}

\noindent\textbf{Datasets.}
We evaluate HopAlign on three widely used MHQA benchmarks covering different evidence sources and reasoning structures.
\textbf{HotpotQA}~\cite{yang2018hotpotqa} requires reasoning across multiple Wikipedia paragraphs in the distractor setting.
\textbf{MuSiQue}~\cite{trivedi2022musique} contains compositional questions built from connected single-hop questions and provides gold decompositions for step-level evaluation.
\textbf{2WikiMultiHopQA}~\cite{ho2020constructing} combines Wikipedia passages with Wikidata-derived relations, emphasizing entity-centric reasoning across documents.

\noindent\textbf{Baselines.}
We compare HopAlign with nine baselines. Prompting baselines include direct input--output prompting (I/O) and Chain-of-Thought (CoT)~\cite{wei2022chain}. Retrieval-augmented baselines include ReAct~\cite{yao2023react}, DualRAG~\cite{cheng2025dualrag}, ChainRAG~\cite{zhu2025mitigating}, and QDRAG~\cite{ammann2025question}. Recent structure-guided and adaptive-refinement baselines include LogicRAG~\cite{chen2026logicrag}, REAP~\cite{zhu2026reap}, and SiGIR~\cite{chu2025selfcritique}.

\noindent\textbf{Metrics.}
We report Exact Match (EM)~\cite{yang2018hotpotqa} and token-level F1~\cite{trivedi2022musique} as the primary answer metrics. We additionally report Semantic Accuracy ($\mathrm{Acc}^{\dagger}$)~\cite{ji2025resource}, which accepts normalized exact matches directly and uses a fixed GPT-4.1~\citep{openai2025gpt41} judge at temperature 0 to evaluate semantic equivalence for the remaining predictions. All values are percentages on a 0--100 scale, and differences are reported in percentage points.

\noindent\textbf{Implementation Details.}
We use Qwen2.5-32B-Instruct~\citep{qwen2024qwen25} and Qwen3-8B with thinking disabled~\citep{yang2025qwen3} as backbone LLMs. Unless stated otherwise, we use a sampling temperature of 0.7, $K=4$ candidates, $T=2$ refinement rounds, and a maximum of $M=6$ reasoning hops. For each query, bge-base-en-v1.5~\citep{xiao2024c} retrieves five passages. SPRING~\citep{bevilacqua2021one} constructs the question structure, and the independently trained history-aware RM remains fixed throughout inference. Experiments use one NVIDIA H800 80GB GPU.

\subsection{Overall Performance}

\noindent\textbf{Main Results.}
Table~\ref{tab:main_result} reports final-answer results across three MHQA benchmarks and two LLM backbones. HopAlign achieves the best result in all 18 combinations of datasets, metrics, and backbones, with statistically significant gains over the strongest baseline in every setting. Relative to the strongest F1 baseline for each dataset and backbone, HopAlign improves by 2.2--4.3 points. The corresponding EM and $\mathrm{Acc}^{\dagger}$ results show that these gains hold under both lexical and semantic answer evaluation.

\noindent\textbf{Comparison with Strong Baselines.}
REAP is the strongest baseline in most settings, while LogicRAG remains consistently competitive. HopAlign exceeds REAP by 1.1--4.3 points across all datasets, metrics, and backbones and also outperforms LogicRAG in every setting. The final-answer gains therefore hold against recent adaptive-planning and structure-guided retrieval methods.

\noindent\textbf{Consistency across Backbones and Benchmarks.}
With Qwen2.5-32B-Instruct, HopAlign improves F1 over the strongest baseline by 2.7, 4.3, and 2.7 points on HotpotQA, MuSiQue, and 2WikiQA, respectively. With Qwen3-8B, the corresponding gains are 2.8, 2.2, and 3.8 points. These comparable improvements demonstrate consistent final-answer gains across backbone sizes and benchmark settings.

\subsection{Ablation Study}

\noindent\textbf{Role of Dynamic Structural Alignment.}
Table~\ref{tab:ablation} separates access to question structure from dynamic activation of the structural requirement for the current hop. Removing the active requirement reduces F1 by 8.6--10.3 points. Providing the full structure at every hop remains 4.6--6.1 points below HopAlign, showing that global structural context alone does not specify what must be resolved next. A fixed requirement order narrows the gap but still trails HopAlign by 2.1--3.6 points. Conditioning candidate generation directly on the active requirement with the same diagnosis and refinement lowers F1 by 1.6--2.1 points. Together, these variants show that the benefit comes not merely from providing question structure, but from selecting the structural requirement relevant to the current reasoning state.

\noindent\textbf{Roles of Diagnosis and Revision.}
Table~\ref{tab:ablation} also isolates the history-aware RM, the low-scoring reference, diagnostic feedback, and feedback-guided execution update. Replacing RM-based pair selection with the first and last sampled candidates reduces F1 by 3.2--4.2 points, while replacing the RM with one Qwen3-8B selection call lowers F1 by 0.7--0.9 points. Removing the low-scoring reference costs 2.1--2.4 points. To isolate diagnostic feedback, we retain the binary \textsc{Gap}/\textsc{NoGap} decision and the same early-stopping rule but omit the rationale and gap types, so that the updater receives no textual feedback from the diagnosis. When a gap is detected, the updater directly revises the current execution conditioned only on the accumulated context and active structural requirement; this reduces F1 by 3.8--4.3 points. Omitting feedback-guided execution update yields the largest decrease of 5.6--6.7 points. Together, these ablations support the mechanisms through which HopAlign addresses the execution gap: dynamically selecting the structural requirement for the current reasoning state, diagnosing the execution against that requirement, and using the resulting textual feedback to revise the execution before advancing.

\begin{table}[t]
\centering
\small
\setlength{\tabcolsep}{2.5pt}
\begin{tabular}{lccc}
\toprule
\textbf{Method} & \textbf{HotpotQA} & \textbf{MuSiQue} & \textbf{2WikiQA} \\
\midrule
\textbf{HopAlign} & \textbf{66.8} & \textbf{38.9} & \textbf{59.3} \\
\midrule
\multicolumn{4}{l}{\textit{Structural Alignment Variants}} \\
w/o Active Requirement & 58.2 & 29.2 & 49.0 \\
w/ Full Structure Context & 62.2 & 33.7 & 53.2 \\
w/ Static Requirement Order & 64.7 & 35.9 & 55.7 \\
w/ Requirement-Cond. Gen. & 65.2 & 36.8 & 57.7 \\
\midrule
\multicolumn{4}{l}{\textit{Execution Optimization Variants}} \\
w/o History-Aware RM & 63.3 & 34.7 & 56.1 \\
w/ LLM-Based Selector & 66.1 & 38.0 & 58.5 \\
w/o Low-Scoring Reference & 64.4 & 36.8 & 57.0 \\
w/o Diagnostic Feedback & 62.9 & 34.6 & 55.5 \\
w/o Execution Update & 60.8 & 32.2 & 53.7 \\
\bottomrule
\end{tabular}
\caption{Ablation results for structural alignment and execution optimization using Qwen3-8B. All variants are based on HopAlign; ``w/'' and ``w/o'' denote with and without, respectively. Values are F1 (\%).}
\label{tab:ablation}
\end{table}

\begin{table}[t]
\centering
\small
\setlength{\tabcolsep}{6pt}
\begin{tabular}{lccc}
\toprule
\textbf{Structure Source} & \textbf{HotpotQA} & \textbf{MuSiQue} & \textbf{2WikiQA} \\
\midrule
CAIL & 62.0 & 34.8 & 54.7 \\ 
T5 & 63.5 & 36.0 & 56.6 \\ 
Graphene & 65.7 & 37.2 & 58.3 \\ 
Qwen2.5-32B & 64.2 & 35.9 & 57.1 \\
\midrule
SPRING & \textbf{66.8} & \textbf{38.9} & \textbf{59.3} \\
\bottomrule
\end{tabular}
\caption{Effect of the question-structure source on HopAlign using Qwen3-8B. Values are F1 (\%).}
\label{tab:structure_source}
\end{table}

\subsection{Sensitivity Analysis}

\noindent\textbf{Robustness to Structure Sources.}
To assess whether HopAlign depends on a specific source of question structure, we construct structures for all three datasets using four parser-based sources, including CAIL~\citep{cai2020amr}, T5~\citep{raffel2020exploring,xu2020improving}, Graphene~\citep{hoang2021ensembling}, and SPRING, as well as an LLM-based source generated by Qwen2.5-32B-Instruct, while holding all downstream execution and evaluation components fixed.

Table~\ref{tab:structure_source} shows that SPRING performs best on all three datasets, with Graphene trailing by only 1.0--1.7 F1 points. All tested sources outperform the w/o Active Requirement variant in Table~\ref{tab:ablation}; even CAIL, the weakest source, leads it by 3.8--5.7 points. The LLM-based source remains 2.2--3.0 points below SPRING. These results show that HopAlign generalizes across both parser- and LLM-based structure sources and benefits further from higher-quality parses.

\begin{table*}[t]
\centering
\small
\setlength{\tabcolsep}{3.2pt}
\begin{tabularx}{\linewidth}{
@{}
l
*{4}{>{\hsize=0.92\hsize\linewidth=\hsize\centering\arraybackslash}X}
@{\hspace{4pt}}
*{3}{>{\hsize=1.107\hsize\linewidth=\hsize\centering\arraybackslash}X}
@{}
}
\toprule &
\multicolumn{4}{c}{\textbf{Gold-Aligned Execution Validity}} &
\multicolumn{3}{c}{\textbf{Execution-Gap Analysis}} \\
\cmidrule(l{0.5em}r{0.75em}){2-5}
\cmidrule(r){6-8}
\textbf{Method}
& \textbf{Query}
& \textbf{Evidence}
& \textbf{Answer}
& \textbf{Joint}
& \textbf{Local Validity}
& \textbf{Req. Satisfied}
& \textbf{Gap Rate} $\downarrow$
\\
\midrule
QDRAG
& 52.5 & 52.8 & 60.1 & 25.3
& 65.7 & 39.4 & 58.4  \\
REAP
& \underline{55.0} & 55.5 & \underline{64.9} & \underline{30.4}
& \underline{70.8} & \underline{44.2} & \underline{53.0} \\
\midrule
HopAlign (w/o Active Req.)
& 54.2 & \underline{56.4} & 61.4 & 29.7
& 68.4 & 42.7 & 54.2 \\
\textbf{HopAlign}
& \textbf{70.3} & \textbf{67.1} & \textbf{69.5} & \textbf{41.6}
& \textbf{75.6} & \textbf{58.9} & \textbf{39.8} \\
\bottomrule
\end{tabularx}
\caption{
Execution-level analysis on 5,643 positionally aligned non-final MuSiQue execution attempts using Qwen3-8B. ``Active Req.'' denotes the inference-time active structural requirement; ``Req. Satisfied'' and ``Gap Rate'' use a gold-derived structural requirement for evaluation, with Gap Rate measuring the percentage of locally valid executions that do not satisfy it. Values are percentages, and missing executions are counted as failures. Best results are bolded and second-best results underlined.
}
\label{tab:execution_analysis}
\end{table*}

\noindent\textbf{Test-Time Budget and Efficiency.}
To examine how HopAlign trades performance against test-time computation, Figure~\ref{fig:sensitivity} varies the refinement budget $T$ and candidate number $K$ and compares inference cost across methods. Panels (a) and (b) show that mean F1 peaks at the default settings of $T=2$ and $K=4$, with no further gains from larger budgets. Panel (c) shows that HopAlign achieves the highest mean F1 of 55.0\% at 13.3 seconds per example. Compared with QDRAG, HopAlign gains 6.4 F1 points with 3.8 seconds of additional latency and higher token usage. Compared with REAP, it uses 73.4\% fewer total tokens, improves mean F1 by 3.0 points, and reduces mean latency by 58.8\%.

\begin{table}[t]
\centering
\small
\setlength{\tabcolsep}{4pt}
\begin{tabular}{@{}lcccc@{}}
\toprule
\textbf{Execution State} & \textbf{Query} & \textbf{Evidence} & \textbf{Answer} & \textbf{Joint} \\
\midrule
Before revision ($\tilde{x}_t^{(\tau-1)}$) & 57.1 & 53.6 & 59.1 & 28.7 \\
After revision ($\tilde{x}_t^{(\tau)}$) & \textbf{69.5} & \textbf{66.1} & \textbf{68.7} & \textbf{41.8} \\
\midrule
$\Delta$ & +12.4 & +12.5 & +9.6 & +13.1 \\
\bottomrule
\end{tabular}
\caption{Execution validity before and after feedback-guided revision on 3,805 paired gold-aligned non-final MuSiQue events using Qwen3-8B. Values are percentages; $\Delta$ gives the after-minus-before change in percentage points.}
\label{tab:update_correction}
\end{table}

\subsection{Intermediate Execution Analysis}

\noindent\textbf{Execution Validity and Execution-Gap Analysis.}
Intermediate-answer accuracy alone does not show whether an execution requests the required information and grounds its answer in supporting evidence. We therefore evaluate query alignment, evidence support, and answer correctness; joint validity requires all three conditions. A fixed GPT-4.1 judge assesses query alignment and evidence support, while answer correctness follows $\mathrm{Acc}^{\dagger}$. Against human labels on 200 adjudicated executions, answer correctness and joint validity judgments attain 93.6\% and 86.1\% F1, respectively. Although QDRAG shows strong hop-level accuracy, its joint validity is only 25.3\%; HopAlign reaches 41.6\%, exceeding REAP and HopAlign (w/o Active Req.) by 11.2 and 11.9 points, respectively. Its largest gains occur in query alignment and evidence support, consistent with the active structural requirement guiding query and evidence revision.

To measure the execution gap directly, we derive a gold-derived structural requirement $c_j^\star$ at each position from the MuSiQue decomposition and preceding gold answers. Independent judges assess whether the execution is locally valid and whether it satisfies $c_j^\star$. On 200 manually adjudicated executions, the local-validity and requirement-satisfaction judges achieve 90.9\% and 89.1\% F1, respectively. Compared with REAP, HopAlign raises requirement satisfaction from 44.2\% to 58.9\% and reduces the execution-gap rate from 53.0\% to 39.8\%. The paired difference in execution-gap rate, defined as $\mathrm{GapRate}_{\mathrm{REAP}}-\mathrm{GapRate}_{\mathrm{HopAlign}}$, is 13.2 percentage points; 10,000 paired question-level bootstrap resamples yield a 95\% confidence interval of [10.6, 15.9]. Under order-free semantic alignment of Table~\ref{tab:execution_analysis}'s executions with the same judge, gap rates are 47.2\% for REAP and 37.1\% for HopAlign, a 10.1-point advantage. These results provide direct evidence that local execution validity does not ensure progress toward answering the original question and that HopAlign reduces this mismatch by aligning executions with the active structural requirement.

\noindent\textbf{Effect of Feedback-Guided Revision.}
To test whether diagnosis-derived feedback improves the selected execution within a hop, Table~\ref{tab:update_correction} compares validity before and after revision. Query alignment, evidence support, and answer correctness increase by 12.4, 12.5, and 9.6 points, respectively. The larger gains in query alignment and evidence support indicate that revision improves what the execution asks for and how its answer is grounded, rather than merely changing the answer. Joint validity rises by 13.1 points from 28.7\% to 41.8\%, demonstrating that these improvements co-occur within the revised execution.

\begin{table}[t]
\centering
\small
\setlength{\tabcolsep}{12pt}
\begin{tabular}{lccc}
\toprule
\textbf{Method} & \textbf{Hop 1} & \textbf{Hop 2} & \textbf{Hop 3} \\
\midrule
QDRAG    & 63.3 & 58.4 & 51.4 \\
LogicRAG & 68.9 & 56.7 & 47.6 \\
SiGIR    & 71.8 & 55.3 & 40.1 \\
REAP     & 73.7 & 57.2 & 49.8 \\
\textbf{HopAlign} & \textbf{80.1} & \textbf{59.0} & \textbf{54.4} \\
\bottomrule
\end{tabular}
\caption{Intermediate-answer accuracy by reasoning depth on MuSiQue using Qwen3-8B. Values are $\mathrm{Acc}^{\dagger}$ (\%) on aligned non-final answers; missing predictions count as incorrect.}
\label{tab:intermediate_execution}
\end{table}

\noindent\textbf{Accuracy across Reasoning Depths.}
Table~\ref{tab:intermediate_execution} shows that HopAlign has the highest gold-aligned intermediate-answer accuracy at every evaluated hop. At Hop 3, it retains 54.4\%, exceeding the strongest baseline by 3.0 points. Thus, its final-answer gains are accompanied by consistently more accurate intermediate predictions across the evaluated reasoning trajectory, including its deepest measured hop.

\section{Conclusion}

We presented HopAlign, a test-time framework that aligns intermediate executions with question-derived structure to reduce the execution gap in MHQA. At each hop, an active structural requirement guides diagnosis and revision of retrieval-grounded executions. Across three benchmarks and two backbones, HopAlign improves final-answer performance and joint execution validity while reducing the execution-gap rate. These results show that structure-aligned optimization helps intermediate executions advance reasoning toward answering the original question.

\clearpage
\section*{Acknowledgments}
This work was supported in part by the Hubei Key Research and Development Program of China under Grant No.~2024BAA008 and the National Natural Science Foundation of China under Grant No.~62677026.

\bibliography{aaai2027}

\clearpage
\appendix
\raggedbottom

\section{Complete Inference Procedure}
\label{app:inference_algorithm}

Algorithm~\ref{alg:hopalign} presents the complete inference procedure of HopAlign. Candidate generation and history-aware ranking use the accumulated reasoning context $H$, while the active structural requirement is introduced after ranking to guide diagnosis and revision. The requirement is activated once per hop and remains fixed throughout all refinement rounds at that hop.

\begin{algorithm}[H]
\caption{HopAlign Inference}
\label{alg:hopalign}
\begin{algorithmic}[1]
\raggedright
\item[\textbf{Input:}] Multi-hop question $Q$
\item[\textbf{Parameters:}] Number of candidates $K$; maximum update rounds $T$; maximum hops $M$
\item[\textbf{Output:}] Final answer or most recent intermediate answer
\STATE $(G_Q,\mathcal{C}_Q)\leftarrow\mathrm{Structure}(Q)$
\STATE $H\leftarrow\mathrm{InitContext}(Q)$
\STATE $B\leftarrow\mathrm{GroundQuestionSlots}(G_Q,Q)$
\STATE $a^{\mathrm{last}}\leftarrow\emptyset$
\FOR{$t=1$ to $M$}
    \STATE $\mathcal{X}_t\leftarrow\mathrm{GenerateAndExecute}(H,K)$
    \STATE $(x_t^+,x_t^-)\leftarrow\mathrm{Rank}_{R_\theta}(H,\mathcal{X}_t)$
    \STATE $c_t\leftarrow\mathrm{Activate}(\mathcal{C}_Q,B)$
    \IF{$c_t=\emptyset$}
        \STATE \textbf{break}
    \ENDIF
    \STATE $\tilde{x}_t\leftarrow x_t^+$
    \STATE $D_t\leftarrow\mathrm{Diagnose}(H,c_t,x_t^+,x_t^-)$
    \FOR{$\tau=1$ to $T$}
        \IF{$\mathrm{Verdict}(D_t)=\textsc{NoGap}$}
            \STATE \textbf{break}
        \ENDIF
        \STATE $\nabla_t\leftarrow\mathrm{Feedback}(H,c_t,\tilde{x}_t,D_t)$
        \STATE $\tilde{x}_t\leftarrow\mathrm{TargetedUpdateAndExecute}(H,c_t,\tilde{x}_t,\nabla_t)$
        \STATE $D_t\leftarrow\mathrm{Diagnose}(H,c_t,\tilde{x}_t)$
    \ENDFOR
    \STATE $H\leftarrow H\mathbin{\|}[\tilde{x}_t]$
    \IF{$\mathrm{Answer}(\tilde{x}_t)\neq\emptyset$}
        \STATE $B[v_t]\leftarrow\mathrm{Answer}(\tilde{x}_t)$
        \STATE $a^{\mathrm{last}}\leftarrow\mathrm{Answer}(\tilde{x}_t)$
    \ENDIF
    \IF{$v_{\mathrm{ans}}\in\mathrm{dom}(B)$}
        \RETURN $B[v_{\mathrm{ans}}]$
    \ENDIF
\ENDFOR
\RETURN $a^{\mathrm{last}}$
\end{algorithmic}
\end{algorithm}

Here, $\mathrm{GenerateAndExecute}(H,K)$ first generates $K$ reasoning-intent/query pairs from $H$, invokes the retrieval tool, selects supporting spans from the returned passages, and extracts an intermediate answer from those spans for each candidate. $\mathrm{Rank}_{R_\theta}$ ranks the candidates according to their query--evidence--answer utility scores. $\mathrm{TargetedUpdateAndExecute}$ revises the components identified by the diagnosis and re-executes all downstream operations affected by the revision. The operator $\mathbin{\|}$ appends the returned execution to the accumulated reasoning context. A nonempty intermediate answer is then bound to $v_t$ in $B$.

If \textsc{NoGap} is reached, refinement terminates early. Otherwise, HopAlign performs all $T$ updates and uses the final revised execution as the output of the current hop. When that execution contains no answer, the binding state is unchanged, so the same requirement can remain ready at the next hop; the appended execution still records the failed attempt in $H$. If the final answer slot remains unresolved when no requirement is ready or the maximum hop budget is reached, the algorithm returns the most recent nonempty intermediate answer as its fallback final output.

\section{Additional Method Details}
The prompts serialize the original question $Q$ and the executions from previous hops as separately labeled fields. Together, these fields constitute the accumulated reasoning context $H_t$ in Section~\ref{sec:problem_formulation}.

\subsection{Question Structure Construction}
\label{app:structure_conversion}
SPRING produces a linearized AMR graph, which we decode into PENMAN triples. The conversion to $\mathcal{C}_Q$ is deterministic and proceeds as follows. First, inverse roles such as \texttt{:ARG0-of} are converted to their forward form by reversing the edge, multi-token names are collapsed into their surface forms, and repeated concepts retain stable identifiers. The \texttt{amr-unknown} node is preserved as the final answer slot $v_{\mathrm{ans}}$; \texttt{:instance} triples provide concept types but do not themselves define resolved values.

Second, we identify question-grounded anchors, including named entities, constants, and explicit referential descriptions, and retain the relation paths connecting these anchors to $v_{\mathrm{ans}}$. For each relation on these paths, the arguments already grounded in the question or produced by an upstream relation form the prerequisite slots $\mathcal{P}_j$. The unresolved argument that must be supplied for downstream reasoning becomes the target slot $v_j$. The relation field $\rho_j$ retains the predicate, semantic-role direction, and explicit qualifiers such as location, time, polarity, or comparison arguments. Slots that refer to the same AMR variable share one identifier, allowing one requirement's target to serve as another's prerequisite.

Finally, requirements that share slots are connected through those prerequisite--target dependencies. Their serialized order is not treated as an execution plan. Only question-grounded anchors initialize $B_1$; all remaining target slots are populated by evidence-supported intermediate answers during inference. This conversion preserves each relation that an execution must establish rather than reducing the AMR graph to an unordered entity list.

\subsection{Structural Requirement Activation}
Requirement activation operates on the structural frontier in Eqs.~\ref{eq:frontier}--\ref{eq:activate}. Operationally, the values already recorded in $B_t$ instantiate the known arguments of a requirement, and its target slot specifies the value that the current execution should establish. A requirement becomes ready only when every prerequisite slot has been resolved and its target remains unresolved. Among ready requirements, HopAlign selects the requirement whose target has the shortest directed dependency-path distance to $v_{\mathrm{ans}}$, with normalized graph order used only to break ties between independent branches. In a chain, each returned intermediate answer makes the downstream relation ready. In a comparison question, requirements for the compared entities can be resolved independently before the comparison relation becomes ready. Consequently, the active requirement is determined by the information resolved so far rather than by a precomputed execution order. The accumulated reasoning context $H_t$ conditions candidate generation, while the binding state $B_t$ determines the active requirement used to diagnose and revise the selected execution.

\subsection{Worked Requirement-Activation Example}
For the example in Figure~\ref{fig:framework}, let $s_{\mathrm{perf}}$ denote the performer described by \textit{Lots More Blues, Rags and Hollers}, $s_{\mathrm{city}}$ the formation-city slot, $s_{\mathrm{water}}$ the body-of-water slot, and $s_{\mathrm{gulf}}$ the question-grounded constant \textit{Gulf of Mexico}. The \texttt{amr-unknown} node defines the answer slot $v_{\mathrm{ans}}$. Table~\ref{tab:requirement_construction_example} shows how the relevant local subgraphs become relation-centered requirements. The relation field $\rho_j$ retains the AMR predicate and semantic-role structure; labels such as ``formation location'' are explanatory glosses rather than newly generated relations. The requirements form a dependency set, and their row order does not prescribe the order in which they are executed.

The Hop 2 panel of Figure~\ref{fig:framework} shows the downstream \texttt{:ARG1-of (empty)} edge to identify where the water-body binding will be used. The current execution is diagnosed against $\rho_{\mathrm{water}}$ in Table~\ref{tab:requirement_construction_example}; the emptying relation becomes active after the water body is bound.

\begin{table*}[t]
\centering
\small
\setlength{\tabcolsep}{5pt}
\renewcommand{\arraystretch}{1.05}
\begin{tabularx}{\textwidth}{@{}l l X l@{}}
\toprule
\textbf{Requirement} & \textbf{Prerequisite Slots $\mathcal{P}_j$} & \textbf{Relation Subgraph $\rho_j$} & \textbf{Target Slot $v_j$} \\
\midrule
$c_{\mathrm{form}}$
& $\{s_{\mathrm{perf}}\}$
& \begin{tabular}[t]{@{}l@{}}
  \texttt{(city} \\
  \quad\texttt{:location-of (form-01} \\
  \qquad\texttt{:ARG1 performer))}
  \end{tabular}
& $s_{\mathrm{city}}$ \\
\addlinespace
$c_{\mathrm{water}}$
& $\{s_{\mathrm{city}}\}$
& \begin{tabular}[t]{@{}l@{}}
  \texttt{(body-of-water} \\
  \quad\texttt{:location city)}
  \end{tabular}
& $s_{\mathrm{water}}$ \\
\addlinespace
$c_{\mathrm{empty}}$
& $\{s_{\mathrm{water}},s_{\mathrm{gulf}}\}$
& \begin{tabular}[t]{@{}l@{}}
  \texttt{(empty-02} \\
  \quad\texttt{:ARG1 body-of-water} \\
  \quad\texttt{:ARG2 (gulf} \\
  \qquad\texttt{:name ``Gulf of Mexico''} \\
  \qquad\texttt{:location amr-unknown))}
  \end{tabular}
& $v_{\mathrm{ans}}$ \\
\bottomrule
\end{tabularx}
\caption{Requirement construction for the running example. Each requirement preserves a local relation subgraph and identifies its prerequisite slots and the target slot populated by the returned execution.}
\label{tab:requirement_construction_example}
\end{table*}

The initial binding state records the question-grounded performer description and gulf constant:
\begin{equation}
B_1=\left\{
\begin{array}{l}
s_{\mathrm{perf}}\mapsto\mbox{performer of the named work},\\
s_{\mathrm{gulf}}\mapsto\mbox{Gulf of Mexico}
\end{array}
\right\}.
\end{equation}
Table~\ref{tab:requirement_activation_example} traces the resulting frontier updates. At the first hop, only $c_{\mathrm{form}}$ has all prerequisite slots resolved. Recording the returned answer Minneapolis fills $s_{\mathrm{city}}$ and makes $c_{\mathrm{water}}$ ready. The next returned answer, Mississippi River, fills $s_{\mathrm{water}}$ and activates the terminal emptying relation. Finally, recording Mississippi River Delta fills $v_{\mathrm{ans}}$ and terminates inference. The example illustrates the distinction between question structure and a static plan: the structure specifies the reasoning dependencies, while the information resolved so far determines each active structural requirement.

\begin{table*}[t]
\centering
\small
\setlength{\tabcolsep}{4pt}
\renewcommand{\arraystretch}{1.05}
\begin{tabularx}{\textwidth}{@{}c X l l X X@{}}
\toprule
\textbf{Hop} & \textbf{Bindings in $B_t$} & \textbf{Frontier $\mathcal{F}_t$} & \textbf{Active $c_t$} & \textbf{Returned Answer} & \textbf{New Binding} \\
\midrule
1
& $s_{\mathrm{perf}}$: performer of the named work; $s_{\mathrm{gulf}}$: Gulf of Mexico
& $\{c_{\mathrm{form}}\}$
& $c_{\mathrm{form}}$
& Minneapolis
& $s_{\mathrm{city}}\mapsto\mbox{Minneapolis}$ \\
2
& Previous values; $s_{\mathrm{city}}$: Minneapolis
& $\{c_{\mathrm{water}}\}$
& $c_{\mathrm{water}}$
& Mississippi River
& $s_{\mathrm{water}}\mapsto\mbox{Mississippi River}$ \\
3
& Previous values; $s_{\mathrm{water}}$: Mississippi River
& $\{c_{\mathrm{empty}}\}$
& $c_{\mathrm{empty}}$
& Mississippi River Delta
& $v_{\mathrm{ans}}\mapsto\mbox{Mississippi River Delta}$ \\
\bottomrule
\end{tabularx}
\caption{Structural requirement activation for the running example. Each returned execution updates the binding state, and the information resolved so far determines the active requirement for the next hop.}
\label{tab:requirement_activation_example}
\end{table*}

\subsection{Candidate Execution and Expansion}
At each hop, one LLM request with $n=K$ samples intent--query pairs from $H_t$ ($K=4$ and temperature 0.7 by default). In the supplementary implementation, the LLM returns each intent and query as JSON, and the Python agent passes the query to the retriever. A separate LLM call selects supporting spans $e_t^i$ from the returned passages and derives the intermediate answer $a_t^i$ from those spans. The resulting execution records the intent, query, evidence, and answer. The active structural requirement is introduced after RM ranking, when the highest-scoring execution is diagnosed.

We use bge-base-en-v1.5 to rank the passages supplied with each benchmark example and pass the top five to the completion prompt. The execution stores selected spans rather than the full retrieval result. If the passages do not support the query, the prompt instructs the model to return \texttt{null} for both evidence and answer. The supplementary implementation also discards spans that do not occur in the retrieved passages after case and whitespace normalization, records the passage ID for each retained span, and clears the answer if no span is retained. This check establishes where the span came from, not whether it supports the answer. When $K=1$, HopAlign diagnoses the single execution directly against the active requirement without a contrastive reference.

The update action determines the agent's next tool use. An intent- or query-level gap triggers a query rewrite, a new retrieval call, and a fresh evidence-grounded answer. When the query already targets the active requirement but the tool observation is insufficient, HopAlign preserves the intent and query, retrieves the next five ranked passages, and extracts new supporting spans. An answer-level gap retains the intent, query, and evidence and asks the agent to re-extract the answer from the retained spans. When diagnosis identifies multiple gap types, the affected operations are re-executed in dependency order. These actions preserve the execution as a coupled state: when the query changes, its evidence and answer are regenerated from the new tool observation rather than reused from the preceding execution.

\subsection{History-Aware Reward Model}
\label{app:history_aware_rm}
The history-aware RM is a BERT-base cross-encoder~\citep{devlin2019bert} with a scalar prediction head. Its input concatenates the original question and previous executions in $H_t$ with the candidate's query, evidence, and answer, using field delimiters. The RM input excludes the candidate intent, $G_Q$, and $c_t$. Diagnosis uses the intent and the active requirement to assess progress separately. For inputs exceeding 512 tokens, we retain the most recent context and the complete query, evidence, and answer fields.

We construct outcome-supervised preferences from 2,000 randomly sampled questions from each of the official HotpotQA and 2WikiMultiHopQA training splits. GPT-4.1 uses the same tool interface, retrieval configuration, and execution schema as the inference-time agent to generate exploratory rollouts. We use the Chat Completions API with the fixed \texttt{gpt-4.1-2025-04-14} snapshot~\citep{openai2025gpt41}, temperature 0.7, top-$p$ 1.0, and a 1,024-token output limit.

For each question, we first generate one RM-free seed trajectory by sampling a single execution at each hop and then select one nonterminal history $H_t$ uniformly from that trajectory. At this shared history, one request with $n=4$ samples four reasoning-intent/query pairs. Each query is executed against the retriever, and the returned passages are completed into evidence and answer fields using the same grounding procedure as candidate generation. For each resulting candidate, two independent continuation rollouts begin from the shared history augmented with that candidate. Each continuation follows the same single-execution, RM-free policy and terminates when it produces a final answer or reaches the shared six-hop limit. NumPy PCG64 initialized with seed 42 produces a distinct API seed for every request; we retain the seed, request identifier, and system fingerprint. Question sampling, nonterminal-history sampling, and the question-level training/validation split also use seed 42.

Gold final answers are used only after rollout completion. For continuation $n$ of candidate $x_t^i$, we define the terminal outcome
\begin{equation}
z_{i,n}=
\mathbb{I}\!\left[
\operatorname{Norm}(\hat{A}_{i,n})
=
\operatorname{Norm}(A^\star)
\right],
\end{equation}
where $\operatorname{Norm}(\cdot)$ applies the same lowercase, punctuation, article, and whitespace normalization used by the normalized exact-match evaluation. A parsed continuation that reaches the hop limit without producing a final answer receives $z_{i,n}=0$; tool-execution or parsing failures are marked malformed and handled by the filtering rule below. The rollout value of a candidate is
\begin{equation}
u_t^i=\frac{1}{2}\sum_{n=1}^{2}z_{i,n}.
\end{equation}
For candidates with the same history, $u_t^i>u_t^j$ yields the preference $(H_t,x_t^i)\succ(H_t,x_t^j)$. Tied values yield no pair. These labels come from normalized exact match on final answers. GPT-4.1 generates the rollouts; its judge verdicts are used separately for evaluation.

We mark length-limited, refused, empty, invalid-tool, and unparsable responses as malformed. Requests that time out or return HTTP 429 or 5xx are retried up to three times with exponential backoff and marked malformed if all retries fail. We retain questions with a complete seed trajectory, four valid candidates, two valid continuations per candidate, and at least one untied preference pair.

We split the eligible questions from each source into 90\% training and 10\% validation, keeping all histories, branches, continuations, and preference pairs from a question in the same partition. Neither MuSiQue examples nor gold decompositions, gold intermediate answers, or step-level supporting-fact labels are used to construct preferences or select the checkpoint. Filtering retains 78.6\% of the sampled questions. With rollout values in $\{0,0.5,1\}$, eligible questions yield an average of 3.75 preference pairs on HotpotQA and 3.48 on 2WikiQA.

\begin{table}[t]
\centering
\small
\setlength{\tabcolsep}{1pt}
\begin{tabular}{@{}lrrrr@{}}
\toprule
\textbf{Source} & \textbf{Sampled} & \textbf{Eligible}
& \textbf{Questions} & \textbf{Pairs} \\
\midrule
HotpotQA & 2,000 & 1,663 & 1,497 / 166 & 5,617 / 623 \\
2WikiQA & 2,000 & 1,479 & 1,331 / 148 & 4,635 / 516 \\
\midrule
Total & 4,000 & 3,142 & 2,828 / 314 & 10,252 / 1,139 \\
\bottomrule
\end{tabular}
\caption{Construction statistics for RM preference data. Questions and Pairs report training / validation counts. An eligible question yields at least one non-tied preference pair, and all pairs from one question remain in the same partition.}
\label{tab:rm_data_statistics}
\end{table}

For a preferred and dispreferred candidate, let $s^{+}=R_{\theta}(H,q^{+},e^{+},a^{+})$ and $s^{-}=R_{\theta}(H,q^{-},e^{-},a^{-})$. Following pairwise reward modeling~\citep{ouyang2022training}, the RM is trained with
\begin{equation}
\mathcal{L}_{\mathrm{RM}}=-\log\sigma\!\left(s^+-s^-\right).
\end{equation}
We train for three epochs with AdamW, a learning rate of $2\times10^{-5}$, batch size 16, weight decay 0.01, a linear schedule with 10\% warmup, and bfloat16 precision. We use seed 42 and select the checkpoint that ranks the highest proportion of validation pairs correctly. The selected RM is frozen across all three benchmarks, so evaluation on MuSiQue tests transfer without training or checkpoint selection on that dataset.

\paragraph{Cost Accounting.}
The inference measurements in Appendix~\ref{app:cost_analysis} include frozen RM scoring and all test-time LLM calls. Rollout collection and BERT training are one-time costs excluded from these per-example measurements.

\subsection{Structure-Aligned Diagnosis and Update}
The initial diagnosis receives $H_t$, the active requirement $c_t$, the highest-scoring execution $x_t^+$, and the lowest-scoring execution $x_t^-$ in a fixed order. It evaluates $x_t^+$ against $c_t$ and uses $x_t^-$ only as a contrastive reference for localizing the initial gap; the lower-scoring execution is not treated as a gold negative. After an update, the revised execution is assessed directly against the unchanged $c_t$. Both diagnosis modes evaluate the reasoning intent, executable query, supporting evidence, and intermediate answer against the active requirement. Each diagnosis returns a binary verdict and a natural-language rationale; when a gap remains, it identifies one or more affected components from \{\textsc{Intent}, \textsc{Query}, \textsc{Evidence}, \textsc{Answer}\}. The prompts receive neither gold decompositions nor gold intermediate answers.

\textsc{NoGap} has a local, hop-level meaning. It indicates that the current execution addresses the relation in $c_t$, selects evidence that supports that relation, and provides a valid answer for the target slot. It does not indicate that the final answer has already been derived unless the target of $c_t$ is $v_{\mathrm{ans}}$. A \textsc{NoGap} decision enables early stopping within the current hop; otherwise, HopAlign applies at most $T$ feedback-guided updates and uses the final revised execution as the hop output. The returned execution is appended to the accumulated reasoning context, and a nonempty intermediate answer is bound to the target slot, potentially activating a downstream requirement.

Textual diagnosis and feedback generation use temperature 0. A rewritten query is executed before reassessment, ensuring that its evidence and intermediate answer correspond to the revised information need. The contrastive reference is used only for the initial diagnosis, whereas the active structural requirement remains the criterion throughout all updates and reassessments at that hop.

\section{Additional Experimental Details}

\subsection{Dataset Splits and Preprocessing}
All reported main results use the official development splits because the benchmark test answers are not publicly available. We use the HotpotQA distractor development split, the answerable MuSiQue development split, and the 2WikiMultiHopQA development split. Only the HotpotQA and 2WikiMultiHopQA training splits supply rollout preferences for the history-aware RM; MuSiQue is excluded from RM construction. The official training splits of all three benchmarks separately supply trajectories for the post-training experiment. No development or test question is used for parameter training or trajectory filtering.

We retain every example in the selected development splits. Passage titles and paragraph boundaries are preserved, and retrieval is performed over the candidate passages supplied with each example. Gold supporting-fact annotations are not exposed to the retriever or backbone LLM. Text normalization strips non-printing characters, standardizes whitespace, and keeps original surface forms intact.

\subsection{Baseline Implementation Details}
\label{app:baseline_details}
We reproduce each baseline using the source specified in Table~\ref{tab:baseline_protocol}. Code-based reproductions use fixed snapshots of the official repositories, while the remaining methods follow the procedures and prompts reported in their papers and appendices. All methods are evaluated on the same examples with the same backbone checkpoint and answer-extraction protocol. Retrieval-based methods use the benchmark-provided passage collection, bge-base-en-v1.5, and a top-five retrieval depth when compatible with the original method. Method-specific graph construction, reranking, recursive planning, critique, and exploration operations are retained. Stochastic proposal and reasoning calls use temperature 0.7 and top-$p$ 0.9; deterministic state-update and final-answer extraction calls use temperature 0.

Beyond the nine baselines in the main paper, we additionally compare HopAlign with DCSK~\cite{chen2025following} and RISE~\cite{he2025rise}. Table~\ref{tab:complete_baseline_results} reports the complete results.

Table~\ref{tab:baseline_protocol} summarizes the source and inference budget used for each reproduction. ReAct, ChainRAG, LogicRAG, REAP, and SiGIR use the listed official repository commits. We reproduce DualRAG from its paper and appendix. The repository linked by the QDRAG paper contained no files at the time of evaluation, so we reproduce its published decomposition, retrieval, reranking, and generation prompts. For DCSK, we use the released prompts together with the paper and appendix; RISE is reproduced from its paper and appendix. We change only model-specific API syntax, retrieval-backend calls needed by the shared corpus, and output parsing. No baseline prompt receives HopAlign-specific structures, active requirements, diagnoses, or RM scores.

\begin{table*}[t]
\centering
\small
\renewcommand{\arraystretch}{1.06}
\setlength{\tabcolsep}{5pt}
\begin{tabularx}{\textwidth}{@{}>{\raggedright\arraybackslash}p{0.09\textwidth}>{\raggedright\arraybackslash}p{0.21\textwidth}>{\raggedright\arraybackslash}X>{\raggedright\arraybackslash}p{0.26\textwidth}@{}}
\toprule
\textbf{Method} & \textbf{Version / Source} & \textbf{Prompt and Procedure} & \textbf{Inference Budget / Retrieval} \\
\midrule
I/O & Shared evaluation harness & Direct-answer instruction with the common final-answer schema. & One generation call; no retrieval. \\ \addlinespace[0.2em]
CoT & Shared evaluation harness & Zero-shot step-by-step reasoning followed by the common final-answer schema. & One reasoning call; no retrieval. \\ \addlinespace[0.2em]
ReAct & Official code, commit \texttt{6bdb3a1} & Released HotpotQA Thought--Action--Observation prompt, with only tool names and answer parsing adapted. & At most six actions; top five passages per retrieval action. \\ \addlinespace[0.2em]
DualRAG & Reproduction from paper and appendix & Reasoning-augmented Querying and progressive Knowledge Aggregation prompts, preserving their alternating state update. & At most six RaQ--pKA cycles; top five passages per retrieval. \\ \addlinespace[0.2em]
ChainRAG & Official code, commit \texttt{0f115b1} & Released decomposition, missing-entity completion, sentence-graph expansion, and final synthesis prompts. & At most six sub-questions; top-five seed retrieval followed by released graph expansion. \\ \addlinespace[0.2em]
QDRAG & Paper prompts; linked repository contained no files & Decompose the question, retrieve for the original and decomposed queries, merge and deduplicate, rerank against the original question, and generate from the final evidence. & At most six sub-questions; top five per query and top five after reranking. \\ \addlinespace[0.2em]
LogicRAG & Official code, commit \texttt{72a298c} & Released logic-dependency graph construction, graph linearization, rolling-memory, and answer prompts. & At most six graph-execution rounds; top five passages per retrieval. \\ \addlinespace[0.2em]
REAP & Official code, commit \texttt{bed78b8} & Released decomposer, Sub-task Planner, Fact Extractor, re-planning, and synthesis prompts under the shared backbone. & At most five recursive cycles; top five passages per Fact Extractor call. \\ \addlinespace[0.2em]
SiGIR & Official code, commit \texttt{9904063} & Released decomposition, evidence-grounded reasoning, self-critique, and beam-selection prompts. & Beam size four, at most six reasoning steps, and top five passages per branch. \\
\midrule
\multicolumn{4}{@{}l}{\textit{Supplementary baselines reported in Table~\ref{tab:complete_baseline_results}}} \\
DCSK & Released prompts, paper, and appendix & Dynamic structured-knowledge selection and combination prompts. & At most six reasoning steps; shared top-five retrieval. \\ \addlinespace[0.2em]
RISE & Reproduction from paper and appendix & Question decomposition, retrieve-then-read, and self-critique prompts. & At most six reasoning steps; top five passages per retrieval. \\
\bottomrule
\end{tabularx}
\caption{Baseline reproduction details. Repository commits identify the exact snapshots used for code-based reproductions; the other entries identify the published materials used to reconstruct each method. $K$, $T$, and $M$ are reported only when the corresponding branching, refinement, or reasoning budget exists for that method.}
\label{tab:baseline_protocol}
\end{table*}

\begin{table*}[t]
\centering
\small
\setlength{\tabcolsep}{1.8pt}
\begin{tabular*}{\linewidth}{@{\extracolsep{\fill}}l ccc ccc ccc}
\toprule
\textbf{Method} &
\multicolumn{3}{c}{\textbf{HotpotQA}} &
\multicolumn{3}{c}{\textbf{MuSiQue}} &
\multicolumn{3}{c}{\textbf{2WikiQA}} \\
\cmidrule(lr){2-4} \cmidrule(lr){5-7} \cmidrule(lr){8-10}
& \textbf{EM} & \textbf{F1} & \textbf{Acc$^{\dagger}$}
& \textbf{EM} & \textbf{F1} & \textbf{Acc$^{\dagger}$}
& \textbf{EM} & \textbf{F1} & \textbf{Acc$^\dagger$} \\
\midrule
\multicolumn{10}{c}{\emph{Qwen2.5-32B-Instruct}} \\
\midrule
I/O       & 17.9 & 23.6 & 25.1 &  2.2 &  4.8 &  4.2 & 13.6 & 14.3 & 14.3 \\
CoT       & 23.3 & 31.4 & 32.8 &  5.8 & 11.5 &  9.8 & 22.6 & 25.3 & 25.1 \\
ReAct     & 53.1 & 68.4 & 72.1 & 28.3 & 40.8 & 40.9 & \underline{65.5} & 73.8 & 73.9 \\
DCSK      & 45.5 & 59.0 & 62.4 & 14.7 & 22.1 & 31.3 & 41.2 & 46.9 & 46.2 \\
DualRAG   & 51.3 & 66.6 & 70.5 & 28.2 & 37.8 & 38.4 & 54.7 & 61.4 & 63.5 \\
ChainRAG  & 48.7 & 65.4 & 69.9 & 27.1 & 40.6 & 42.1 & 53.4 & 62.4 & 63.0 \\
QDRAG     & 58.2 & 72.5 & 76.0 & 32.9 & 41.8 & 43.8 & 63.6 & 72.2 & 74.6 \\
LogicRAG  & 57.6 & 72.3 & 75.0 & 33.3 & 43.3 & 44.9 & 64.7 & 74.4 & 75.7 \\
SiGIR     & 50.4 & 65.4 & 69.0 & 32.7 & 42.6 & 44.3 & 47.7 & 55.6 & 57.9 \\
RISE      & 38.8 & 51.7 & 55.4 &  8.0 & 17.2 & 15.2 & 30.8 & 39.1 & 43.0 \\
REAP      & \underline{59.0} & \underline{73.5} & \underline{76.2} & \underline{34.1} & \underline{44.4} & \underline{46.1} & 65.3 & \underline{75.0} & \underline{76.8} \\
\textbf{HopAlign} & \textbf{61.2} & \textbf{76.2} & \textbf{78.2} & \textbf{37.0} & \textbf{48.7} & \textbf{50.3} & \textbf{66.4} & \textbf{77.7} & \textbf{78.6} \\
\midrule
\multicolumn{10}{c}{\emph{Qwen3-8B}} \\
\midrule
I/O       &  5.0 &  7.6 & 10.1 &  0.4 &  1.0 &  7.1 &  1.0 &  1.1 &  2.2 \\
CoT       & 19.6 & 28.2 & 27.0 &  3.7 & 10.2 &  9.7 & 21.3 & 25.2 & 23.2 \\
ReAct     & 41.9 & 54.9 & 54.8 & 16.8 & 26.7 & 22.8 & 42.1 & 49.1 & 46.3 \\
DCSK      & 44.7 & 56.3 & 60.6 & 12.1 & 16.8 & 17.5 & 39.4 & 43.4 & 44.8 \\
DualRAG   & 44.2 & 56.5 & 54.5 & 19.0 & 27.0 & 23.4 & 37.4 & 46.3 & 39.2 \\
ChainRAG  & 31.6 & 50.2 & 53.2 & 15.6 & 30.1 & 36.1 & 21.2 & 36.4 & 42.8 \\
QDRAG     & 49.2 & 63.3 & 64.7 & \underline{28.3} & \underline{36.7} & 35.2 & 39.1 & 45.9 & 48.9 \\
LogicRAG  & 48.6 & 62.5 & 63.8 & 27.5 & 35.7 & 36.4 & 45.9 & 53.2 & 54.7 \\
SiGIR     & 48.3 & 62.2 & 62.3 & 26.2 & 35.1 & 33.5 & 35.2 & 42.8 & 40.2 \\
RISE      & 31.0 & 42.4 & 41.0 &  4.6 & 13.5 & 13.7 & 25.7 & 30.9 & 32.7 \\
REAP      & \underline{49.8} & \underline{64.0} & \underline{65.5} & 28.1 & 36.4 & \underline{37.2} & \underline{47.6} & \underline{55.5} & \underline{56.6} \\
\textbf{HopAlign} & \textbf{51.2} & \textbf{66.8} & \textbf{68.3} & \textbf{31.5} & \textbf{38.9} & \textbf{39.4} & \textbf{51.6} & \textbf{59.3} & \textbf{60.3} \\
\bottomrule
\end{tabular*}
\caption{Complete results including the supplementary DCSK and RISE baselines, reported as the mean of three independent runs. All values are percentages and are reported to one decimal place.}
\label{tab:complete_baseline_results}
\end{table*}

\subsection{Evaluation Protocol}
\label{app:evaluation_protocol}
Before computing EM and token-level F1, predictions and references are lowercased, stripped of punctuation and English articles, and normalized for whitespace following the official HotpotQA evaluation. Variants of yes/no answers are normalized to \texttt{yes} or \texttt{no}. An unanswered example receives zero for all metrics.

For $\mathrm{Acc}^{\dagger}$, normalized exact matches are first marked correct. Each remaining prediction is evaluated with the fixed GPT-4.1 API snapshot \texttt{gpt-4.1-2025-04-14} at temperature 0, top-$p$ 1.0, seed 42, and a 128-token output limit. The judge receives only the question, one reference answer, and one prediction, and returns a binary JSON verdict with \texttt{correctness} set to \texttt{yes} when the prediction is semantically equivalent to the reference, allowing aliases and paraphrases but excluding partial, overly general, or contradictory answers. A malformed output is retried once and, if still malformed, scored as an incorrect prediction. The same prompt and API snapshot are used for every method and backbone.

For the significance markers in Table~\ref{tab:main_result}, we compare HopAlign with the strongest rerun baseline for the same dataset, backbone, and metric using 10,000 paired bootstrap resamples at the question level. Each resample uses the same sampled question IDs for both methods and recomputes their metric difference. The two-sided empirical $p$-value is obtained from the proportions of resampled differences on either side of zero with an add-one finite-sample correction. A gain is marked significant when $p<0.05$.

Execution validity is evaluated after positionally aligning each predicted non-final execution with its corresponding gold intermediate step. Query alignment measures whether the predicted executable query requests the information specified by the gold sub-question. Evidence support measures whether the candidate evidence is sufficient to derive the gold intermediate answer for that sub-question. Both use the same fixed GPT-4.1 snapshot: the query judge receives the gold sub-question and predicted query, while the evidence judge additionally receives the gold intermediate answer and candidate evidence. Both return JSON binary verdicts, with malformed outputs handled using the same retry policy. Intermediate-answer correctness follows the $\mathrm{Acc}^{\dagger}$ protocol above, and joint validity requires query alignment, evidence support, and answer correctness to hold for the same step. For QDRAG and REAP, the generated sub-question or sub-task, retrieved passages, and intermediate answer instantiate the query, evidence, and answer fields, respectively. Results are micro-averaged over 5,643 positionally aligned non-final execution attempts. Specifically, the 2,417 unique questions in \texttt{musique\_ans\_v1.0\_dev.jsonl} define 3,987 gold non-final positions (the first $m-1$ steps of each $m$-hop question), and Table~\ref{tab:execution_analysis} counts all 5,643 initial and refinement execution attempts aligned against those gold positions. We compare HopAlign with QDRAG, REAP, and HopAlign (w/o Active Req.); the ablation removes $c_t$ from diagnosis and update while retaining candidate generation, RM ranking, and the remaining execution procedure.

For execution-gap analysis, the gold-derived structural requirement $c_j^\star$ at each aligned non-final position is derived from the MuSiQue gold decomposition and preceding gold answers and is not exposed during inference. Local validity is assessed without $c_j^\star$: an execution is locally valid when its query is coherent in the accumulated reasoning context, its evidence supports its intermediate answer, and that answer addresses the query. Requirement satisfaction is assessed separately and holds when the complete execution establishes the relation and target specified by $c_j^\star$. Let $L_j$ and $P_j$ denote these two binary judgments; a missing execution is assigned $L_j=P_j=0$. The execution-gap rate is
\begin{equation}
\mathrm{GapRate}
=
\frac{\sum_j\mathbb{I}[L_j=1\land P_j=0]}
{\sum_j\mathbb{I}[L_j=1]}.
\label{eq:execution_gap_rate}
\end{equation}

To quantify uncertainty in execution-gap comparisons, we perform 10,000 paired bootstrap resamples at the question level. Each resampled question retains all of its positionally aligned non-final executions, preserving dependence among hops from the same trajectory. For each resample $b$, we recompute the execution-gap rates of HopAlign and REAP and record the paired difference
\begin{equation}
\Delta_{\mathrm{Gap}}^{(b)}
=
\mathrm{GapRate}_{\mathrm{REAP}}^{(b)}
-
\mathrm{GapRate}_{\mathrm{HopAlign}}^{(b)}.
\label{eq:execution_gap_bootstrap}
\end{equation}
We report the 2.5th and 97.5th percentiles of the bootstrap distribution as the 95\% confidence interval. On the full evaluation set, the execution-gap rates are 53.0\% for REAP and 39.8\% for HopAlign, yielding an observed paired difference of 13.2 percentage points. The corresponding 95\% confidence interval is [10.6, 15.9] percentage points. Because the interval lies entirely above zero under the direction defined in Eq.~\ref{eq:execution_gap_bootstrap}, the bootstrap comparison consistently favors the lower execution-gap rate of HopAlign. The interval reflects variation across questions while preserving dependence among steps from the same trajectory; the reliability of both underlying judgments is evaluated in Appendix~\ref{app:gap_judge_reliability}.

\subsection{Model and Retrieval Configuration}
\label{app:model_retrieval}
We use the public Qwen2.5-32B-Instruct and Qwen3-8B checkpoints. Qwen3-8B is run with thinking disabled. The same backbone is used for candidate generation, textual diagnosis, execution update, and answer extraction. Candidate intents and queries are sampled with temperature 0.7, top-$p$ 0.9, and at most 1,024 generated tokens. Evidence-span and answer extraction, diagnosis, and update use temperature 0; RM scoring is deterministic. Main inference experiments use random seeds 42, 123, and 2027, and reported results average the three independent runs. The one-time RM training uses seed 42. Unless varied in a sensitivity experiment, HopAlign uses $K=4$, $T=2$, and a six-hop budget.

Passages are embedded independently with bge-base-en-v1.5 and ranked by cosine similarity to the executable query. The initial retrieval returns five passages. Evidence expansion retrieves ranks 6--10 for the unchanged query, whereas a rewritten query triggers a new ranking and retrieves its top five passages. All retrieval-based methods share precomputed passage embeddings. Experiments are run in Python 3.10.16 under Ubuntu 22.04.4 LTS on a server with two Intel Xeon Platinum 8458P CPUs and one NVIDIA H800 80GB GPU across all experimental runs.

\subsection{Sensitivity to Retrieval Depth}
\label{app:retrieval_depth}
We test whether HopAlign depends on the default top-five retrieval depth by varying the number of passages returned per retrieval call, $k_r\in\{1,3,5,10\}$, with Qwen3-8B. The retriever, passage index, backbone, prompts, candidate number $K$, refinement budget $T$, and hop budget are held fixed. The initial retrieval returns up to ranks $1$--$k_r$. If evidence is expanded without rewriting the query, the next call returns the next available block up to ranks $k_r+1$--$2k_r$; a rewritten query instead retrieves up to its new top-$k_r$ passages. This protocol changes only the amount of evidence exposed by each retrieval action while preserving the execution and update procedure. Table~\ref{tab:retrieval_depth} reports answer F1 alongside mean prompt-token usage per example.

\begin{table}[t]
\centering
\small
\setlength{\tabcolsep}{2.5pt}
\begin{tabular}{@{}lccccc@{}}
\toprule
\textbf{$k_r$} & \textbf{Hotpot} & \textbf{MuSiQue} & \textbf{2Wiki} & \textbf{Mean} & \textbf{Prompt (k)} \\
\midrule
1 & 63.5 & 34.1 & 53.2 & 50.2 & 1.9 \\
3 & 66.0 & 37.9 & 58.0 & 54.0 & 2.4 \\
$5^\dagger$ & \textbf{66.8} & \textbf{38.9} & \textbf{59.3} & \textbf{55.0} & 2.8 \\
10 & 66.2 & 38.2 & 58.5 & 54.3 & 4.0 \\
\bottomrule
\end{tabular}
\caption{Sensitivity to the number of passages $k_r$ returned per retrieval call on Qwen3-8B. Dataset columns report F1 (\%); Mean averages F1 across the three datasets, and Prompt reports mean input tokens per example, in thousands, averaged across datasets. $\dagger$ marks the default setting.}
\label{tab:retrieval_depth}
\end{table}

Increasing $k_r$ from 1 to 3 raises mean F1 by 3.8 points, while moving from 3 to 5 adds 1.0 point. Relative to $k_r=1$, the default $k_r=5$ improves F1 by 3.3, 4.8, and 6.1 points on HotpotQA, MuSiQue, and 2WikiQA, respectively. Increasing $k_r$ from 5 to 10 raises mean prompt usage from 2.8k to 4.0k tokens, an approximately 43\% increase, while mean F1 decreases by 0.7 points. Under the tested retrieval setting, performance therefore saturates at the default depth rather than continuing to improve with a larger passage window.

\subsection{Inference Cost Analysis}
\label{app:cost_analysis}
Table~\ref{tab:cost_comparison} compares LLM token usage and end-to-end latency on Qwen3-8B. Prompt and generation tokens are aggregated over every LLM call required for one example, including candidate generation, diagnosis, update, and answer extraction. Latency is measured with batch size one under the shared retrieval setting and excludes evaluation judge calls.

\begin{table*}[t]
\centering
\small
\setlength{\tabcolsep}{4.6pt}
\renewcommand{\arraystretch}{1.0}
\begin{tabular}{lccc ccc ccc}
\toprule
\textbf{Method} &
\multicolumn{3}{c}{\textbf{HotpotQA}} &
\multicolumn{3}{c}{\textbf{MuSiQue}} &
\multicolumn{3}{c}{\textbf{2WikiQA}} \\
\cmidrule(lr){2-4} \cmidrule(lr){5-7} \cmidrule(lr){8-10}
& \textbf{Prompt} & \textbf{Gen.} & \textbf{Time}
& \textbf{Prompt} & \textbf{Gen.} & \textbf{Time}
& \textbf{Prompt} & \textbf{Gen.} & \textbf{Time} \\
\midrule
ReAct
& 1.7k & 0.2k & 9.15s/it
& 2.2k & 0.3k & 13.47s/it
& 2.3k & 0.3k & 11.30s/it \\

QDRAG
& 1.9k & 0.2k & 9.49s/it
& 1.8k & 0.2k & 9.97s/it
& 1.5k & 0.2k & 8.83s/it \\

REAP
& 8.7k & 1.0k & 27.30s/it
& 12.4k & 1.4k & 36.80s/it
& 10.6k & 1.2k & 32.40s/it \\

SiGIR
& 16.1k & 1.2k & 36.87s/it
& 28.2k & 2.0k & 61.18s/it
& 17.4k & 1.4k & 42.81s/it \\

ChainRAG
& 2.1k & 0.1k & 14.93s/it
& 2.5k & 0.1k & 15.54s/it
& 2.0k & 0.1k & 14.12s/it \\

HopAlign
& 2.5k & 0.3k & 12.52s/it
& 2.9k & 0.4k & 13.83s/it
& 2.9k & 0.4k & 13.41s/it \\
\bottomrule
\end{tabular}
\caption{
Inference cost comparison on Qwen3-8B.
Prompt and Gen. denote the average input and generated tokens per example, respectively.
Time denotes average wall-clock latency per example and excludes evaluation judge calls.
}
\label{tab:cost_comparison}
\end{table*}

As shown in Figure~\ref{fig:sensitivity}, HopAlign gains 6.4 mean F1 points over QDRAG at an average cost of 3.8 additional seconds per example. Compared with REAP, it gains 3.0 mean F1 points while using 73.4\% fewer total tokens and reducing mean latency by 58.8\%. These are end-to-end comparisons: each method retains its own retrieval and generation schedule.

Under the same measurement settings, LogicRAG averages 2.3k, 3.7k, and 1.6k total tokens per example on HotpotQA, MuSiQue, and 2WikiQA, with latencies of 15.11, 18.38, and 11.28 seconds. DualRAG averages 3.7k, 5.5k, and 3.3k total tokens, with latencies of 15.14, 20.40, and 11.76 seconds in the same dataset order.

In the selector comparison in Table~\ref{tab:ablation}, the frozen RM takes 90 ms per hop and generates no output tokens. Replacing it with one Qwen3-8B selection call takes 517 ms per hop and generates 22 output tokens per call.

\subsection{Reasoning-Enabled Backbone Evaluation}
\label{app:thinking_enabled}
To test whether structure-aligned execution optimization remains beneficial when the backbone generates native reasoning chains, we evaluate HopAlign and REAP on Qwen3-8B with thinking mode enabled, keeping the retrieval setup, candidate and refinement budgets, and evaluation protocol unchanged. Table~\ref{tab:thinking_enabled} shows that HopAlign reaches 67.3\%, 39.7\%, and 59.9\% F1 on HotpotQA, MuSiQue, and 2WikiQA, exceeding REAP by 1.9, 1.4, and 2.9 F1 points.

\begin{table}[t]
\centering
\small
\setlength{\tabcolsep}{4.5pt}
\begin{tabular}{@{}lccc@{}}
\toprule
\textbf{Method} & \textbf{HotpotQA} & \textbf{MuSiQue} & \textbf{2WikiQA} \\
\midrule
REAP (Thinking)     & 65.4 & 38.3 & 57.0 \\
\textbf{HopAlign (Thinking)} & \textbf{67.3} & \textbf{39.7} & \textbf{59.9} \\
\midrule
$\Delta$ & +1.9 & +1.4 & +2.9 \\
\bottomrule
\end{tabular}
\caption{F1 (\%) comparison with thinking enabled on Qwen3-8B under the shared retrieval and evaluation setup.}
\label{tab:thinking_enabled}
\end{table}

\subsection{SFT Data Construction}
As an exploratory supplementary study separate from the test-time HopAlign procedure and its main evaluation, we examine whether successful HopAlign trajectories provide reusable supervision for post-training. The SFT data are constructed by running HopAlign on the official training questions of the three benchmarks. No official development or test example is used for fine-tuning. We retain only trajectories whose final answers match the gold answers after answer normalization and whose execution traces contain valid queries, supporting evidence, and intermediate answers. Each retained trajectory is converted into pseudo step-level supervision: an instance contains $H_t$, the active structural requirement, and the next revised execution. This procedure yields 2,137 successful trajectories and 6,729 step-level training instances. The supervision is pseudo step-level because HotpotQA and 2WikiMultiHopQA do not provide gold intermediate answers; for these datasets, the targets are HopAlign's revised executions rather than annotated decompositions. MuSiQue decompositions separately support step-level evaluation and are not used in RM construction.

\subsection{SFT Training Configuration}
HopAlign-SFT uses LoRA-based supervised fine-tuning~\citep{hu2022lora} on Qwen3-8B under the same no-thinking setting as the main experiments. Each instance takes $H_t$ and the active structural requirement as input and predicts the next revised execution. We apply response-only supervision: the loss is computed on target execution tokens, while the input context is masked. During inference, HopAlign-SFT generates an intent and executable query, invokes the same retriever used in the main experiments, and extracts supporting evidence and an intermediate answer from the returned passages. It does not use RM scoring, contrastive diagnosis, or feedback-guided execution updates.

\begin{table}[!htbp]
\centering
\small
\setlength{\tabcolsep}{6pt}
\begin{tabular}{lc}
\toprule
\textbf{Hyperparameter} & \textbf{Setting} \\
\midrule
Backbone & Qwen3-8B \\
Tuning method & LoRA-based SFT \\
Maximum length & 4096 \\
Epochs & 2 \\
Optimizer & AdamW \\
Learning rate & $1\times10^{-4}$ \\
Scheduler & Cosine \\
Warmup ratio & 0.03 \\
Weight decay & 0.01 \\
Per-device batch size & 2 \\
Gradient accumulation & 8 \\
Effective batch size & 16 \\
LoRA rank & 16 \\
LoRA alpha & 32 \\
LoRA dropout & 0.05 \\
Precision & bf16 \\
\bottomrule
\end{tabular}
\caption{SFT hyperparameters for HopAlign-SFT.}
\label{tab:sft_hyperparameters}
\end{table}

Training is conducted on one NVIDIA H800 80GB GPU. The maximum sequence length is 4096 tokens, and supporting evidence is truncated when necessary while preserving $H_t$ and the active structural requirement. The retained trajectories are split into 90\% training and 10\% held-out SFT validation data before conversion into step-level instances, preventing steps from the same trajectory from appearing in both splits. We select the checkpoint with the lowest held-out validation loss for the downstream evaluation reported here.

\subsection{Trajectory Prompt Control}
The trajectory-prompt control uses the original Qwen3-8B backbone with the same per-step inputs, active structural requirement, tool interface, retriever, and next-execution schema as HopAlign-SFT, but without parameter updates. It generates the intent and query, retrieves the same top-five passages, and extracts evidence and an intermediate answer under the shared execution protocol. It does not use RM scoring, contrastive diagnosis, or feedback-guided update. The comparison tests whether the HopAlign-SFT gains arise from parameter updates rather than exposure to the execution format and active requirement alone. It does not compare HopAlign trajectories with alternative trajectory sources under an equal SFT training budget.

\subsection{Post-Training with Aligned Trajectories}
Within this exploratory protocol, Table~\ref{tab:trajectory_distillation} shows that HopAlign-SFT, trained only on trajectories from the official training splits, improves over the trajectory-prompt control by 18.7--28.8 F1 points. Test-time HopAlign remains 7.5--9.4 points stronger than HopAlign-SFT. Applying HopAlign to the post-trained backbone yields a further 1.3--1.6-point gain and the best result on every dataset. Thus, post-training and test-time execution alignment yield complementary gains across all three benchmarks.

\begin{table}[!htbp]
\centering
\small
\setlength{\tabcolsep}{2.5pt}
\begin{tabular}{@{}lccc@{}}
\toprule
\textbf{Method} & \textbf{HotpotQA} & \textbf{MuSiQue} & \textbf{2WikiQA} \\
\midrule
Qwen3-8B (Traj. Prompt) & 28.6 & 12.7 & 21.9 \\
HopAlign-SFT & 57.4 & 31.4 & 50.7 \\
HopAlign & 66.8 & 38.9 & 59.3 \\
HopAlign-SFT + HopAlign & \textbf{68.1} & \textbf{40.3} & \textbf{60.9} \\
\bottomrule
\end{tabular}
\caption{Post-training utility of HopAlign trajectories using Qwen3-8B. Values are F1 (\%).}
\label{tab:trajectory_distillation}
\end{table}

\section{Additional Analysis}

\subsection{Accuracy across Reasoning Depths}
\label{app:reasoning_depth}
We evaluate intermediate-answer accuracy on the first $m-1$ gold positions of each $m$-hop MuSiQue question. Following Appendix~\ref{app:evaluation_protocol}, we align initial and post-update executions that return an intermediate answer to the gold answer at the corresponding hop. Multiple attempts can therefore be scored against the same gold position. Diagnosis text, update instructions, and retrieval records without an intermediate answer are excluded. A missing prediction counts as incorrect at its gold position, and attempts beyond the non-final positions are ignored. An intermediate answer is marked correct by normalized exact match or by a positive fixed-judge verdict under the $\mathrm{Acc}^{\dagger}$ protocol.

\begin{table}[!htbp]
\centering
\small
\setlength{\tabcolsep}{6pt}
\begin{tabular}{lccc}
\toprule
\textbf{Method} & \textbf{Hop 1} & \textbf{Hop 2} & \textbf{Hop 3} \\
\midrule
HopAlign & 2378 / 2969 & 1146 / 1941 & 399 / 733 \\
\bottomrule
\end{tabular}
\caption{Correct intermediate answers for HopAlign with Qwen3-8B on MuSiQue. Each cell reports correct / total execution attempts at the corresponding gold non-final hop.}
\label{tab:intermediate_counts}
\end{table}

Table~\ref{tab:intermediate_counts} gives the HopAlign counts underlying Table~\ref{tab:intermediate_execution}. Across the 2,417 questions in the official MuSiQue development file (\texttt{musique\_ans\_v1.0\_dev.jsonl}), there are 3,987 gold non-final positions, and the hop-level denominators (2,969, 1,941, and 733) sum to 5,643 aligned initial and post-update execution attempts.

\subsection{Semantic Alignment and Trajectory Length}
\label{app:semantic_alignment}
Table~\ref{tab:trajectory_semantic_alignment} summarizes the trajectories used in the MuSiQue comparison. Mean trajectory length counts execution attempts per question, including refinement attempts where applicable. The missing-step rate measures the share of non-final gold positions without an aligned prediction.

To isolate the effect of step order, we retain the executions and local-validity labels from Table~\ref{tab:execution_analysis}. The fixed GPT-4.1 judge matches executable queries to gold information needs without requiring the original decomposition order. This changes the reference used to assess requirement satisfaction while keeping local validity fixed. Gap rates move from 53.0\% to 47.2\% for REAP and from 39.8\% to 37.1\% for HopAlign. The difference narrows from 13.2 to 10.1 points. The comparison still uses the gold decomposition as its reference, so it tests step order rather than alternative decompositions or valid reasoning paths.

\begin{table}[t]
\centering
\footnotesize
\setlength{\tabcolsep}{2.2pt}
\begin{tabular}{@{}lcccc@{}}
\toprule
\textbf{Method} & \textbf{Len.} & \textbf{Miss} & \textbf{Pos.} & \textbf{Sem.} \\
\midrule
QDRAG & 4.43 & 0.2 & 58.4 & -- \\
REAP & 2.81 & 1.1 & 53.0 & 47.2 \\
HopAlign (w/o Active Req.) & 2.57 & 1.4 & 54.2 & -- \\
\textbf{HopAlign} & \textbf{2.33} & 0.9 & \textbf{39.8} & \textbf{37.1} \\
\bottomrule
\end{tabular}
\caption{Mean trajectory length (Len.), missing-step rate (Miss, \%), positional gap rate (Pos., \%), and semantic-alignment gap rate (Sem., \%) on MuSiQue with Qwen3-8B.}
\label{tab:trajectory_semantic_alignment}
\end{table}

\subsection{Gap Subtypes and Candidate Diversity}
\label{app:gap_subtypes_diversity}
Table~\ref{tab:gap_subtypes} groups execution gaps by the type of mismatch with the gold-derived requirement. Each row is a share of all locally valid executions, so the subtype rates sum to the overall gap rate. Repeating an already resolved relation, the pattern in Figure~\ref{fig:challenge}, accounts for 30.4\% of REAP's gaps. It also shows the largest absolute reduction: from 16.1\% to 9.2\% of locally valid executions.

We embed queries and reasoning intents separately with \texttt{all-MiniLM-L6-v2} and compute cosine similarity for pairs within each candidate set. The mean query and intent similarities are 0.62 and 0.69 for REAP, compared with 0.50 and 0.54 for HopAlign. With redundancy defined as cosine similarity above 0.8, the corresponding shares are 17.9\% and 23.7\% for REAP and 10.3\% and 11.5\% for HopAlign. These statistics show that the candidate sets available for ranking contain fewer near-duplicates in both fields.

\begin{table}[t]
\centering
\small
\setlength{\tabcolsep}{4pt}
\begin{tabular}{@{}lcc@{}}
\toprule
\textbf{Execution-Gap Subtype} & \textbf{REAP (\%)} & \textbf{HopAlign (\%)} \\
\midrule
Repetition of resolved relation & 16.1 & 9.2 \\
Entity / qualifier mismatch & 14.4 & 12.8 \\
Off-target relation & 19.9 & 15.3 \\
Other & 2.6 & 2.5 \\
\midrule
Total Gap Rate & 53.0 & 39.8 \\
\bottomrule
\end{tabular}
\caption{Subtype breakdown of execution-gap events as a share of locally valid MuSiQue executions on Qwen3-8B.}
\label{tab:gap_subtypes}
\end{table}

\subsection{Subgroup and Failed-State Recovery}
\label{app:subgroup_recovery}
Table~\ref{tab:subgroup_recovery} compares state-dependent activation with static ordering on MuSiQue branching questions and HotpotQA comparison questions using Qwen3-8B. The F1 gain is 4.2 points on the MuSiQue subset and 3.0 points on the HotpotQA subset, compared with 3.0 and 2.1 points on the respective full development sets in Table~\ref{tab:ablation}.

The recovery test starts both variants from the same failed intermediate states and gives them equal remaining inference budgets. Final-answer success is 56.6\% for HopAlign and 47.4\% for static ordering. This comparison isolates performance after a failed intermediate execution from the full-trajectory comparisons on the two subsets.

\begin{table}[t]
\centering
\footnotesize
\setlength{\tabcolsep}{2.5pt}
\begin{tabular}{@{}lccc@{}}
\toprule
\textbf{Evaluation Subset} & \textbf{Static} & \textbf{HopAlign} & \textbf{$\Delta$} \\
\midrule
MuSiQue Branching ($n{=}351$, F1) & 31.6 & \textbf{35.8} & +4.2 \\
HotpotQA Comparison ($n{=}1{,}487$, F1) & 61.7 & \textbf{64.7} & +3.0 \\
Failed-State Recovery (Succ. \%) & 47.4 & \textbf{56.6} & +9.2 \\
\bottomrule
\end{tabular}
\caption{Dynamic requirement activation versus static ordering (Static) on branching/comparison subgroups and recovery from identical failed states using Qwen3-8B.}
\label{tab:subgroup_recovery}
\end{table}

\subsection{Execution Judge Reliability}
\label{app:judge_reliability}
This audit evaluates the judgments used to report execution validity in Table~\ref{tab:execution_analysis}. Two annotators with doctoral training in NLP independently label query alignment, evidence support, and answer correctness on 200 positionally aligned non-final MuSiQue executions with Qwen3-8B. They do not see the GPT-4.1 judgments and resolve disagreements through discussion. An execution is jointly valid when all three component labels are positive. Against the adjudicated labels, the $(\mathrm{TP},\mathrm{FP},\mathrm{FN},\mathrm{TN})$ counts are $(110,9,10,71)$ for query alignment, $(94,14,16,76)$ for evidence support, $(116,7,9,68)$ for answer correctness, and $(68,10,12,110)$ for joint validity.

\begin{table}[t]
\centering
\small
\setlength{\tabcolsep}{2.5pt}
\begin{tabular}{@{}lccccc@{}}
\toprule
\textbf{Criterion} & \textbf{Acc.} & \textbf{Prec.}
& \textbf{Rec.} & \textbf{F1} & \textbf{$\kappa$} \\
\midrule
Query alignment    & 90.5 & 92.4 & 91.7 & 92.1 & 0.80 \\
Evidence support   & 85.0 & 87.0 & 85.5 & 86.2 & 0.70 \\
Answer correctness & 92.0 & 94.3 & 92.8 & 93.6 & 0.83 \\
Joint validity     & 89.0 & 87.2 & 85.0 & 86.1 & 0.77 \\
\bottomrule
\end{tabular}
\caption{Agreement of the GPT-4.1-based execution judges with adjudicated human labels on 200 MuSiQue intermediate executions. Accuracy, precision, recall, and F1 are reported as percentages (\%) and treat validity as the positive class. Joint validity requires all three component judgments to be valid. Cohen's $\kappa$ measures agreement between each judge and the adjudicated human labels.}
\label{tab:judge_reliability}
\end{table}

Evidence support has the lowest agreement of the three component judgments (86.2\% F1): a topically relevant passage can still provide only partial or indirect support. Joint validity reaches 86.1\% F1. Table~\ref{tab:judge_reliability} reports the full comparison with the adjudicated labels.

\subsection{Execution-Gap Judge Reliability}
\label{app:gap_judge_reliability}
This audit evaluates both judgments in Eq.~\ref{eq:execution_gap_rate}. At each of 50 non-final MuSiQue positions, we assess the corresponding executions from QDRAG, REAP, HopAlign (w/o Active Req.), and HopAlign, for 200 executions in total. Two annotators independently label local validity and satisfaction of the gold-derived requirement without seeing the automated judgments. Against the adjudicated labels, $(\mathrm{TP},\mathrm{FP},\mathrm{FN},\mathrm{TN})$ equals $(125,10,15,50)$ for local validity and $(82,9,11,98)$ for structural requirement satisfaction.

\begin{table}[t]
\centering
\small
\setlength{\tabcolsep}{2pt}
\begin{tabular}{@{}lcccccc@{}}
\toprule
\textbf{Criterion} & \textbf{$N$} & \textbf{Acc.}
& \textbf{Prec.} & \textbf{Rec.} & \textbf{F1}
& \textbf{$\kappa$} \\
\midrule
Local validity           & 200 & 87.5 & 92.6 & 89.3 & 90.9 & 0.71 \\
Requirement satisfaction & 200 & 90.0 & 90.1 & 88.2 & 89.1 & 0.80 \\
\bottomrule
\end{tabular}
\caption{Agreement of the execution-gap judges with adjudicated human labels on 200 MuSiQue intermediate executions. Accuracy, precision, recall, and F1 are percentages and treat locally valid or requirement-satisfying executions as the positive class. Cohen's $\kappa$ measures agreement between each judge and the adjudicated labels.}
\label{tab:gap_judge_reliability}
\end{table}

The same 50 positions also permit a direct comparison between human and automated execution-gap trends. Table~\ref{tab:human_gap_rate} reports the adjudicated labels for each method. HopAlign has a human execution-gap rate of 42.1\%, compared with 54.3\% for REAP. The 12.2-point difference is close to the 13.2-point difference produced by the automated evaluation on the full set. Because each method contributes only 50 executions, these values offer a descriptive trend check rather than a formal significance test.

\begin{table}[t]
\centering
\footnotesize
\setlength{\tabcolsep}{0pt}
\begin{tabular*}{\linewidth}{@{\extracolsep{\fill}}lccc@{}}
\toprule
\textbf{Method}
& \textbf{Local Valid.}
& \textbf{Req. Sat.}
& \textbf{Gap Rate} $\downarrow$ \\
\midrule
QDRAG & 66.0 (33/50) & 40.0 (20/50) & 60.6 (20/33) \\
REAP & 70.0 (35/50) & 44.0 (22/50) & 54.3 (19/35) \\
HopAlign (w/o Req.) & 68.0 (34/50) & 42.0 (21/50) & 55.9 (19/34) \\
\textbf{HopAlign} & \textbf{76.0 (38/50)} & \textbf{60.0 (30/50)} & \textbf{42.1 (16/38)} \\
\bottomrule
\end{tabular*}
\caption{Execution-gap analysis using adjudicated human labels on the same 50 MuSiQue positions for each method. Values are percentages, with counts shown in parentheses.}
\label{tab:human_gap_rate}
\end{table}

As summarized in Table~\ref{tab:gap_judge_reliability}, both automated judgments agree closely with the adjudicated labels on this sample, achieving 90.9\% and 89.1\% F1.

\subsection{\textsc{NoGap} Detection Reliability}
\label{app:nogap_reliability}
This audit evaluates the requirement selection and early-stopping decisions used during inference. We randomly sample 100 initial and 100 post-update diagnosis events from MuSiQue with Qwen3-8B. Two annotators with doctoral training in NLP see $H_t$, $c_t$, and the current execution, but not the model diagnosis. They label $c_t$ correct if its prerequisites are supported by $H_t$, its target is unresolved, and resolving it would advance the answer. They label the execution alignment-complete if its intent and query address the relation, its evidence supports it, and its answer fills the target slot. This judgment applies to the current hop; it concerns the final answer only when $c_t$ targets $v_{\mathrm{ans}}$.

Agreement is measured before reconciliation. Repeated diagnoses sharing the same $(H_t,c_t)$ context are annotated once for active-requirement correctness. A TP is a \textsc{NoGap} prediction for an alignment-complete execution, whereas an FP is an incorrect \textsc{NoGap} prediction. An FN is a missed alignment-complete execution, and a TN is agreement that the execution requires further refinement. The corresponding $(\mathrm{TP},\mathrm{FP},\mathrm{FN},\mathrm{TN})$ counts are $(35,6,11,48)$ for initial diagnosis and $(52,5,8,35)$ for post-update diagnosis.

\begin{table}[t]
\centering
\small
\setlength{\tabcolsep}{3pt}
\begin{tabular}{@{}lcccc@{}}
\toprule
\textbf{Stage} & \textbf{$N$}
& \textbf{Prec.} & \textbf{Rec.} & \textbf{F1} \\
\midrule
Initial diagnosis     & 100 & 85.4 & 76.1 & 80.5 \\
Post-update diagnosis & 100 & 91.2 & 86.7 & 88.9 \\
Overall               & 200 & 88.8 & 82.1 & 85.3 \\
\midrule
Active-requirement accuracy
& \multicolumn{4}{c}{92.1 (140/152)} \\
Cohen's $\kappa$ (\textsc{NoGap})
& \multicolumn{4}{c}{0.79} \\
Cohen's $\kappa$ (requirement)
& \multicolumn{4}{c}{0.84} \\
\bottomrule
\end{tabular}
\caption{Human evaluation of active-requirement selection and \textsc{NoGap} decisions on MuSiQue with Qwen3-8B. Precision, recall, F1, and active-requirement accuracy are percentages, with \textsc{NoGap} as the positive class. Overall is micro-averaged over the equally sampled initial and post-update events. Requirement accuracy is computed over unique $(H_t,c_t)$ contexts, and Cohen's $\kappa$ is measured before annotator disagreements are reconciled.}
\label{tab:nogap_reliability}
\end{table}

The most common \textsc{NoGap} error in the audit is a missed aligned execution: 19 false negatives versus 11 false positives. Detection F1 is 8.4 points higher on the sampled post-update events than on the initial events. As Table~\ref{tab:nogap_reliability} shows, active-requirement selection reaches 92.1\% accuracy.

\subsection{Feedback-Guided Revision}
We collect 3,805 paired revision events from gold-aligned non-final MuSiQue steps using Qwen3-8B. An event is included when HopAlign applies one feedback-guided update and both the pre-update and post-update executions can be aligned to the same gold step. The pair therefore holds the question, gold target, and trajectory position fixed while changing only the execution produced by that update. Query alignment, evidence support, answer correctness, and joint validity are evaluated with the same judges and definitions used in Table~\ref{tab:execution_analysis}. Multiple events may come from the same question or hop when more than one update is applied, so Table~\ref{tab:update_correction} reports paired descriptive changes rather than treating all events as independent examples.

\subsection{Update Action Composition}
\begin{figure}[t]
    \centering
    \includegraphics[width=0.9\linewidth]{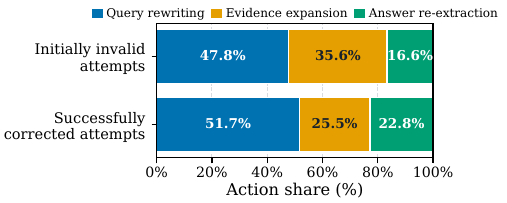}
    \caption{Composition of feedback-guided update actions among initially invalid attempts and successfully corrected attempts on MuSiQue with Qwen3-8B.}
    \label{fig:update_1}
\end{figure}

Figure~\ref{fig:update_1} provides an attempt-level breakdown in which each state transition counts as one update attempt. Query rewriting constitutes 47.8\% of attempts with a jointly invalid pre-state and 51.7\% of successful corrections, making it the most common action among corrected attempts. Evidence expansion accounts for 35.6\% of initially invalid attempts and 25.5\% of successful corrections, while answer re-extraction accounts for 16.6\% and 22.8\%, respectively. Because the action is selected from the diagnosed gap rather than assigned experimentally, these proportions describe the observed revisions and do not estimate the causal effect of each action.

\subsection{Structure Source Sensitivity}
For the structure-source comparison in Table~\ref{tab:structure_source}, each parser receives the same unmodified question, and its output is converted into the normalized requirement tuple $(\mathcal{P}_j,\rho_j,v_j)$ described above. CAIL, the T5-based parser, Graphene, and SPRING use their publicly released English checkpoints. The prompted-LLM source asks Qwen2.5-32B-Instruct to return prerequisite, relation, and target fields under greedy decoding. No structure source is fine-tuned on the three MHQA development sets. The RM, candidate generator, retriever, diagnosis procedure, and update procedure remain fixed, isolating the source used to construct $G_Q$.

\subsection{Structural and Semantic Error Audit}
\label{app:structural_error_audit}
Table~\ref{tab:structural_audit} separates failures recorded on the full development sets from semantic errors identified by two human annotators. Parsing or requirement-construction failures disable structural guidance while leaving the hop budget, RM ranking, diagnosis, and refinement unchanged. If the frontier becomes empty before the answer slot is filled, inference returns the last nonempty answer.

The semantic audit examines errors in constructed graphs that inference does not flag. These errors matter because diagnosis can revise an execution toward the wrong requirement. On Qwen3-8B, the gain over static ordering ranges from 3.7 to 4.3 F1 points on clean graphs and from 0.1 to 1.6 points on graphs with silent errors. Table~\ref{tab:structural_audit} reports the audit rates and gains by dataset.

\begin{table}[t]
\centering
\footnotesize
\setlength{\tabcolsep}{2.5pt}
\begin{tabular}{@{}lccc@{}}
\toprule
\textbf{Metric} & \textbf{HotpotQA} & \textbf{MuSiQue} & \textbf{2WikiQA} \\
\midrule
Parsing failure (\%) & 4.2 & 7.5 & 5.4 \\
Construction failure (\%) & 3.6 & 5.9 & 4.4 \\
Empty-frontier term. (\%) & 4.3 & 6.8 & 5.0 \\
Silent semantic error (\%) & 15.1 & 20.5 & 17.2 \\
\midrule
Gain vs. Static (clean) & +4.3 & +3.7 & +4.0 \\
Gain vs. Static (erroneous) & +1.6 & +0.1 & +1.5 \\
\bottomrule
\end{tabular}
\caption{Structural failures on the full development sets and human-audited semantic errors in question graphs. Gains over static ordering are reported in F1 points for Qwen3-8B.}
\label{tab:structural_audit}
\end{table}

\subsection{Qualitative Case Study}
Table~\ref{tab:case_study} traces a MuSiQue development question about the direction of the river's flow. It shares the performer, city, and river dependencies of the example in Figure~\ref{fig:framework}, but asks for the direction of flow rather than where the river empties. At Hop 2, evidence expansion identifies the Mississippi River, filling the water-body slot in $B_t$. That binding activates the flow-direction requirement at Hop 3. The initial query at that hop identifies the river's source, a supported answer to a different question. The revision redirects the query to the required direction of river flow.

\begin{table}[!t]
\centering
\small
\setlength{\tabcolsep}{12pt}
\begin{tabular}{lcc}
\toprule
\textbf{Error Type} & \textbf{Count} & \textbf{Frequency (\%)} \\
\midrule
Structure & 31 & 15.5 \\
Query     & 54 & 27.0 \\
Evidence  & 68 & 34.0 \\
Answer    & 47 & 23.5 \\
\bottomrule
\end{tabular}
\caption{Distribution of the earliest failure component among 200 failed HopAlign trajectories on the MuSiQue development set using Qwen3-8B. Each trajectory is assigned to one error type under the protocol in Appendix~\ref{app:error_analysis}.}
\label{tab:error_frequency}
\end{table}

\subsection{Error Analysis}
\label{app:error_analysis}
The frequency analysis is defined over Qwen3-8B MuSiQue development questions for which HopAlign produces an incorrect final answer under $\mathrm{Acc}^{\dagger}$ in at least one of the three main-run seeds. We uniformly sample 200 unique question IDs from this population. If a question fails under more than one seed, one failed run is selected uniformly so that every question contributes exactly one trajectory. Two NLP PhD students from our research group independently assign each trajectory to one principal error type: structure, query, evidence, or answer. When a trajectory contains multiple errors, the label is the earliest component whose correction would change the required downstream execution. Disagreements are adjudicated before frequencies are computed, and each frequency is the adjudicated count divided by 200.

This mutually exclusive trajectory-level taxonomy is distinct from the multi-label gap types used during execution diagnosis. A structure error occurs in $G_Q$ construction or structural-requirement activation before an execution is evaluated. The query category includes failures in either the reasoning intent or executable-query formulation because both alter the retrieval objective. Evidence and answer errors correspond directly to the respective execution components. Thus, each failed trajectory receives one earliest principal error label, whereas an online diagnosis may return multiple affected execution components.

As Table~\ref{tab:error_frequency} shows, evidence grounding accounts for 34.0\% of first failures in the sample, the largest share. Table~\ref{tab:error_study} illustrates how each failure type affects later reasoning; each example is a distinct trajectory selected after annotation.

\section{Limitations}
HopAlign revises executions against a fixed question structure. Missing relations, incorrect attachments, or an incorrect answer slot can therefore misdirect revision, as the semantic error audit in Appendix~\ref{app:structural_error_audit} illustrates. Repeated failure to satisfy a requirement could trigger graph verification, reparsing, or relaxation, none of which is part of the current inference procedure. A \textsc{NoGap} decision stops refinement at the current hop. If the budget expires first, a nonempty answer from the final attempt can still be bound and propagate an error downstream.

Generating several candidates and repeating retrieval or answer extraction can increase latency, as the budget and cost comparisons show. Query rewriting and evidence expansion can reach different passages in the supplied collection, but cannot recover evidence absent from it. The RM learns from GPT-4.1 rollouts on HotpotQA and 2WikiMultiHopQA and reflects that rollout policy and its normalized exact-match reward. MuSiQue tests transfer of the frozen RM to a third benchmark without target-dataset RM training.

The human audits characterize GPT-4.1 judge agreement on sampled MuSiQue executions. For HopAlign-SFT, retaining a trajectory based on its final answer does not establish that every intermediate target is correct. The prompt-only control in Table~\ref{tab:trajectory_distillation} isolates the effect of supervised fine-tuning under the shared interface; the comparison does not rank alternative sources of training trajectories.

\section{Prompt Templates}
The prompt tables cover structure construction, candidate execution, diagnosis, revision, and evaluation. Braced names denote template placeholders. Both \texttt{\{history\}} and \texttt{\{question\_and\_history\}} represent $H_t$. In the supplementary implementation, diagnosis and revision pass the value of \texttt{\{active\_constraint\}} under the input key \texttt{active\_structural\_requirement}. The structure prompt returns the list of requirements under the output key \texttt{constraints}.

The structure prompt in Table~\ref{tab:question_structure_construction_prompt} is used for the prompted Qwen2.5-32B structure source in Table~\ref{tab:structure_source}. Its prerequisite, relation, and output fields map to $(\mathcal{P}_j,\rho_j,v_j)$, the same representation used for parser-derived requirements.

The retrieval instruction in Table~\ref{tab:candidate_generation_prompt} describes the agent workflow. The planning call returns \texttt{intent} and \texttt{query} as JSON. The Python agent then executes the query at depth $k_r$ (five passages by default) and supplies the results to the completion prompt in Table~\ref{tab:candidate_completion_prompt}. That prompt takes the retrieved passages as the sole source for \texttt{evidence} and \texttt{answer}.

The diagnosis prompt in Table~\ref{tab:execution_diagnosis_prompt} uses the low-scoring execution as a reference for the initial comparison. After an update, the reference field is \texttt{null} and the active requirement is unchanged. For a \textsc{Gap} verdict, the diagnosis fields supply the input for the next revision.

The update prompt in Table~\ref{tab:execution_update_prompt} returns a primary action. Both \texttt{rewrite\_query} and \texttt{expand\_evidence} use the candidate completion template with newly retrieved passages. The \texttt{reextract\_answer} action uses Table~\ref{tab:answer_reextraction_prompt}, which receives the retained query and evidence spans and updates only the intermediate answer field.

The Semantic Accuracy, Query Alignment, and Evidence Support templates in Tables~\ref{tab:semantic_accuracy_prompt}--\ref{tab:evidence_support_prompt} implement the metrics in Appendix~\ref{app:evaluation_protocol}. Table~\ref{tab:execution_gap_judge_prompts} lists the separate local-validity and requirement-satisfaction prompts. The gold-derived requirement is available to the latter judge only.

Table~\ref{tab:trajectory_prompt_control} gives the control prompt for the post-training comparison. The untuned Qwen3-8B backbone receives the same context and active requirement as HopAlign-SFT. Its proposed query then follows the shared retrieval and evidence-selection pipeline from the main setup.

\clearpage
\begin{table*}[t]
\centering
\small
\setlength{\tabcolsep}{2.2pt}
\renewcommand{\arraystretch}{1.05}
\begin{tabular}{@{}p{0.035\linewidth}p{0.18\linewidth}p{0.33\linewidth}p{0.22\linewidth}p{0.18\linewidth}@{}}
\toprule
\textbf{Hop} & \textbf{States before the Hop} & \textbf{Candidate Executions} & \textbf{Structure-Aligned Diagnosis} & \textbf{Execution Outcome} \\
\midrule
1
&
\textbf{$H_1$:}\newline
$[Q]$.

$Q$: What is the direction of flow of the river by the city where the \textit{Lots More Blues, Rags and Hollers} performer was formed?

\textbf{$B_1$:}\newline
$s_{\mathrm{perf}}\mapsto$ performer of \textit{Lots More Blues, Rags and Hollers}.
&
\textbf{Highest-scoring execution} $x_1^+$

$r_1^+$: identify a city associated with the performer.

$q_1^+$: What city is associated with the performer of \textit{Lots More Blues, Rags and Hollers}?

$e_1^+$: The performer was formed in Minneapolis.

$a_1^+$: Minneapolis

\textbf{Lowest-scoring execution} $x_1^-$

$r_1^-$: identify the performer named in the question.

$q_1^-$: Who performed \textit{Lots More Blues, Rags and Hollers}?

$e_1^-$: \textit{Lots More Blues, Rags and Hollers} was performed by Koerner, Ray \& Glover.

$a_1^-$: Koerner, Ray \& Glover
&
\textbf{Active requirement:}
\texttt{form-01 :ARG1 performer :location city}

\textbf{Diagnosis:}
\texttt{verdict: Gap; gap types: [Query].}
The selected query identifies an associated city but does not establish the required formation relation.

\textbf{Feedback:}
rewrite the query to establish the performer--city formation relation.
&
\textbf{Update:}
query rewrite.

\textbf{Returned execution $\tilde{x}_1$:}

$\tilde{r}_1$: identify the formation city of the performer.

$\tilde{q}_1$:
In which city was the performer of \textit{Lots More Blues, Rags and Hollers} formed?

$\tilde{e}_1$:
The performer was formed in Minneapolis.

$\tilde{a}_1$:
Minneapolis
\\
\midrule
2
&
\textbf{$H_2$:}\newline
$[Q,\tilde{x}_1]$.

\textbf{$B_2$:}\newline
$B_1$, together with\newline
$s_{\mathrm{city}}\mapsto$ Minneapolis.
&
\textbf{Highest-scoring execution} $x_2^+$

$r_2^+$: identify the body of water near Minneapolis.

$q_2^+$: What body of water is near Minneapolis?

$e_2^+$: Minneapolis is a river city with an extensive riverfront.

$a_2^+$: unresolved

\textbf{Lowest-scoring execution} $x_2^-$

$r_2^-$: retrieve general information about Minneapolis.

$q_2^-$: What is Minneapolis known for?

$e_2^-$: Minneapolis is known for its parks and lakes.

$a_2^-$: unresolved
&
\textbf{Active requirement:}
\texttt{body-of-water :location city}

\textbf{Diagnosis:}
\texttt{verdict: Gap; gap types: [Evidence].}
The selected evidence mentions a riverfront but does not identify the water body required by the active requirement.

\textbf{Feedback:}
keep the query focus and expand evidence for the water-body relation.
&
\textbf{Update:}
evidence expansion.

\textbf{Returned execution $\tilde{x}_2$:}

$\tilde{r}_2=r_2^+$.

$\tilde{q}_2=q_2^+$.

$\tilde{e}_2$:
The Mississippi River flows through Minneapolis.

$\tilde{a}_2$:
Mississippi River
\\
\midrule
3
&
\textbf{$H_3$:}\newline
$[Q,\tilde{x}_1,\tilde{x}_2]$.

\textbf{$B_3$:}\newline
$B_2$, together with\newline
$s_{\mathrm{water}}\mapsto$ Mississippi River.
&
\textbf{Highest-scoring execution} $x_3^+$

$r_3^+$: identify where the Mississippi River begins.

$q_3^+$: Where does the Mississippi River originate?

$e_3^+$: The Mississippi River begins at Lake Itasca in northern Minnesota.

$a_3^+$: Lake Itasca

\textbf{Lowest-scoring execution} $x_3^-$

$r_3^-$: retrieve general geographic information about the Mississippi River.

$q_3^-$: Through which states does the Mississippi River pass?

$e_3^-$: The river crosses or borders ten U.S. states.

$a_3^-$: ten states
&
\textbf{Active requirement:}
\texttt{flow-01 :ARG1 river :manner answer-slot}

\textbf{Diagnosis:}
\texttt{verdict: Gap; gap types: [Intent, Query].}
The selected execution identifies the river's source but does not resolve its direction of flow.

\textbf{Feedback:}
rewrite the intent and query to ask how the river flows from its source.
&
\textbf{Update:}
query rewrite.

\textbf{Returned execution $\tilde{x}_3$:}

$\tilde{r}_3$: identify the direction of flow of the Mississippi River.

$\tilde{q}_3$:
In what direction does the Mississippi River flow from its source?

$\tilde{e}_3$:
The Mississippi River rises in northern Minnesota and meanders slowly southwards.

$\tilde{a}_3$:
rises in northern Minnesota and meanders slowly southwards
\\
\bottomrule
\end{tabular}
\caption{HopAlign trajectory for MuSiQue question \texttt{musique\_4hop1\_\_525129\_315334\_131926\_87157}. The state column reports $H_t$ and $B_t$ before each hop, and the final column reports the returned execution $\tilde{x}_t$ updating both states.}
\label{tab:case_study}
\end{table*}

\begin{table*}[t]
\centering
\small
\renewcommand{\arraystretch}{1.05}
\setlength{\tabcolsep}{3pt}
\begin{tabular}{@{}p{0.12\linewidth}p{0.18\linewidth}p{0.50\linewidth}p{0.14\linewidth}@{}}
\toprule
\textbf{Error Type} & \textbf{Failed Component} & \textbf{Representative Failure} & \textbf{Outcome} \\
\midrule

Structure Error
&
Question structure / requirement activation $(G_Q, c_t)$
&
\textbf{Question:} Who is the spouse of the Green performer?
\newline
\textbf{Expected:} The structure should represent \textit{Green} as the title of the work whose performer must be identified.
\newline
\textbf{Observed:} The question structure maps ``Green'' to a political-party entity. The trajectory searches for performers associated with the Green Party.
\newline
\textbf{Failure:} The graph encodes a party affiliation rather than the performer relation for the work titled \textit{Green}.
&
\textbf{Final:} no answer
\newline
\textbf{Gold:} Miquette Giraudy.
\\

\midrule

Query Error
&
Query formulation $(q_t)$
&
\textbf{Question:} What team does the winner of the 2017 BBC African Footballer of the Year play for?
\newline
\textbf{Expected:} After resolving Mohamed Salah, the next query should target the team relation required by the question.
\newline
\textbf{Observed:} The query asks which club Salah played for in 2017 and retrieves Liverpool.
\newline
\textbf{Failure:} The query operationalizes a club--time relation rather than the required team relation, attaching a locally valid answer to the wrong dependency.
&
\textbf{Final:} Liverpool
\newline
\textbf{Gold:} Egypt national football team.
\\

\midrule

Evidence Error
&
Evidence grounding $(e_t)$
&
\textbf{Question:} Where did the arguer that Boris Lagutin's country of citizenship had become an imperialist power declare he would intervene in the Korean conflict?
\newline
\textbf{Expected:} The selected evidence should explicitly establish Lagutin's country of citizenship before the reasoning proceeds.
\newline
\textbf{Observed:} The evidence only states that Lagutin was a Soviet boxer, which is insufficient to ground the citizenship relation.
\newline
\textbf{Failure:} An indirect evidence fragment is mistakenly recorded in the history, causing later executions to conflate the citizenship, imperialism, and intervention relations.
&
\textbf{Final:} no answer
\newline
\textbf{Gold:} the Politburo.
\\

\midrule

Answer Error
&
Answer extraction $(a_t)$
&
\textbf{Question:} In \textit{Willy Wonka and the Chocolate Factory}, who played the character that the group who performs \textit{MMXIV} was named after?
\newline
\textbf{Expected:} Once the trace resolves the group as Veruca Salt, the answer should be extracted from evidence about the corresponding character.
\newline
\textbf{Observed:} The selected evidence states that the character was played by Julie Dawn Cole, but the final response reports insufficient information.
\newline
\textbf{Failure:} The evidence is sufficient, but answer extraction fails to bind the supported answer.
&
\textbf{Final:} insufficient information
\newline
\textbf{Gold:} Julie Dawn Cole.
\\

\bottomrule
\end{tabular}
\caption{Representative failure cases from HopAlign trajectories on the MuSiQue development set. Each case is categorized by the earliest component whose failure prevents correct completion.}
\label{tab:error_study}
\end{table*}

\begin{table*}[t]
\centering
\begingroup
\small
\setlength{\tabcolsep}{6pt}
\renewcommand{\arraystretch}{1.05}
\begin{tabularx}{\textwidth}{X}
\toprule
\textbf{Question Structure Construction Prompt} \\
\midrule

\textbf{Role Description:} \\
You construct a relation-centered question structure for multi-hop question answering.
Given an input question, identify the dependencies required to derive its answer and express them as structural requirements with prerequisite slots, a relation to establish, and a target slot. \\

\addlinespace[0.5em]
\textbf{Goals:} \\
1. Preserve the entities, events, relations, qualifiers, and answer requirement expressed in the input question. \\
2. Decompose the question into the smallest set of relation-centered requirements needed to derive the answer. \\
3. Specify prerequisite slots so that each requirement becomes eligible only after its required inputs are resolved. \\
4. Ensure that the target slot of the terminal requirement is the answer requested by the original question. \\

\addlinespace[0.5em]
\textbf{Rules:} \\
- Use only information expressed in the input question; do not introduce external facts or inferred entities. \\
- Each requirement must describe one relation to be established. \\
- Encode dependencies through shared prerequisite and target slots; list order does not determine execution order. \\
- Preserve relation direction, temporal qualifiers, locations, and other required modifiers. \\
- Reuse the same slot name when a later requirement depends on an earlier target. \\
- Do not generate sub-questions, retrieval queries, evidence, or answers. \\

\addlinespace[0.5em]
\textbf{Input Fields:} \\
Original Question: \{question\} \\

\addlinespace[0.5em]
\textbf{Output Format (JSON Only):} \\
\{ \\
\hspace{1em} "constraints": [ \\
\hspace{2em} \{ \\
\hspace{3em} "prerequisites": ["question-grounded slot or preceding target slot"], \\
\hspace{3em} "relation": "relation to establish", \\
\hspace{3em} "output": "newly resolved slot" \\
\hspace{2em} \} \\
\hspace{1em} ], \\
\hspace{1em} "answer\_slot": "slot requested by the original question" \\
\} \\

\addlinespace[0.5em]
\textbf{Instruction (Strict):} Output ONLY a valid JSON object that matches the schema. Do not include explanations, markdown formatting, or any text outside the JSON object. \\
\bottomrule
\end{tabularx}
\caption{Prompt for question-structure construction.}
\label{tab:question_structure_construction_prompt}
\endgroup
\end{table*}

\begin{table*}[t]
\centering
\begingroup
\small
\setlength{\tabcolsep}{6pt}
\renewcommand{\arraystretch}{1.05}
\begin{tabularx}{\textwidth}{X}
\toprule
\textbf{Candidate Intent-and-Query Prompt} \\
\midrule

\textbf{Role Description:} \\
You are the Candidate Execution Agent in HopAlign.
Given the accumulated reasoning context $H_t$, identify one useful next reasoning intent and produce one executable natural-language query that can retrieve evidence for a single intermediate answer. \\

\addlinespace[0.5em]
\textbf{Goals:} \\
1. Identify one useful next reasoning step from the original question and previous executions contained in $H_t$. \\
2. Generate a specific retrieval-ready query for that step. \\
3. Preserve entities and intermediate answers already resolved in the history. \\

\addlinespace[0.5em]
\textbf{Rules:} \\
- Use only the information contained in $H_t$. \\
- Do not assume facts unsupported by the history. \\
- Target one reasoning step rather than combining multiple steps. \\
- Do not guess the intermediate or final answer. \\

\addlinespace[0.5em]
\textbf{Tool Use:} \\
After producing the query, invoke retrieval exactly once at the configured depth $k_r$ (default: five passages). The returned passages become the factual observation for completing this candidate execution. \\

\addlinespace[0.5em]
\textbf{Input Fields:} \\
Accumulated Reasoning Context $H_t$: \{history\} \\

\addlinespace[0.5em]
\textbf{Output Format (JSON Only):} \\
\{ \\
\hspace{1em} "intent": "A concise description of the next reasoning goal.", \\
\hspace{1em} "query": "A retrieval-ready natural-language query for the next step." \\
\} \\

\addlinespace[0.5em]
\textbf{Instruction (Strict):} Output ONLY a valid JSON object with non-empty \texttt{intent} and \texttt{query} fields. Do not include explanations, markdown formatting, or any text outside the JSON object. \\
\bottomrule
\end{tabularx}
\caption{Prompt for sampling the reasoning intent and executable query of a candidate execution.}
\label{tab:candidate_generation_prompt}
\endgroup
\end{table*}

\begin{table*}[t]
\centering
\begingroup
\small
\setlength{\tabcolsep}{6pt}
\renewcommand{\arraystretch}{1.05}
\begin{tabularx}{\textwidth}{X}
\toprule
\textbf{Candidate Evidence-and-Answer Completion Prompt} \\
\midrule

\textbf{Role Description:} \\
You continue a candidate execution after observing passages returned by the retrieval tool.
Select only passages that directly support the executable query, copy the shortest sufficient supporting spans verbatim, and derive the intermediate answer from those spans. \\

\addlinespace[0.5em]
\textbf{Rules:} \\
- Treat the returned passages as the only factual source. \\
- The evidence must support both the requested relation and the intermediate answer. \\
- Do not paraphrase evidence, combine unsupported statements, or use parametric knowledge. \\
- If the passages are insufficient, set both \texttt{evidence} and \texttt{answer} to \texttt{null}. \\

\addlinespace[0.5em]
\textbf{Input Fields:} \\
Accumulated Reasoning Context $H_t$: \{question\_and\_history\} \\
Reasoning Intent: \{intent\} \\
Executable Query: \{query\} \\
Tool Observation (Retrieved Passages): \{retrieved\_passages\} \\

\addlinespace[0.5em]
\textbf{Output Format (JSON Only):} \\
\{ \\
\hspace{1em} "evidence": ["Verbatim supporting span from a retrieved passage."], \\
\hspace{1em} "answer": "The intermediate answer, or null if unsupported." \\
\} \\

\addlinespace[0.5em]
\textbf{Instruction (Strict):} Output ONLY a valid JSON object with \texttt{evidence} and \texttt{answer}. Do not include explanations, markdown formatting, or text outside the JSON object. \\
\bottomrule
\end{tabularx}
\caption{Prompt for completing a candidate execution from externally retrieved passages.}
\label{tab:candidate_completion_prompt}
\endgroup
\end{table*}

\begin{table*}[t]
\centering
\begingroup
\small
\setlength{\tabcolsep}{6pt}
\renewcommand{\arraystretch}{1.05}
\begin{tabularx}{\textwidth}{X}
\toprule
\textbf{Structure-Aligned Execution Diagnosis Prompt} \\
\midrule

\textbf{Role Description:} \\
You are the Structure-Aligned Execution Diagnoser in HopAlign.
Given the accumulated reasoning context, an active structural requirement, a current execution, and an optional contrastive reference, determine whether the current execution jointly establishes the active requirement. If it does not, identify every affected execution component. \\

\addlinespace[0.5em]
\textbf{Goals:} \\
1. Determine whether the current execution addresses the relation and target slot specified by the active requirement. \\
2. When a contrastive reference is provided, use it to sharpen the initial diagnosis of the current execution. \\
3. Return a verdict, all affected gap types, and a concise rationale. \\

\addlinespace[0.5em]
\textbf{Evaluation Criteria:} \\
1. The reasoning intent targets the relation in the active requirement. \\
2. The executable query requests the information required by that relation. \\
3. The supporting evidence supports that relation. \\
4. The intermediate answer fills the target slot specified by the active requirement. \\

\addlinespace[0.5em]
\textbf{Rules:} \\
- Evaluate the current execution against the active structural requirement rather than a general notion of topical relevance. \\
- Treat the contrastive reference as an informative comparison, not as a gold negative. \\
- If the contrastive reference is \texttt{null}, diagnose the current execution directly against the active requirement. \\
- Use only these gap types: \texttt{Intent}, \texttt{Query}, \texttt{Evidence}, and \texttt{Answer}. Report every type affected by the current execution; multiple types may be present when an error propagates. \\
- If every condition is satisfied, set \texttt{verdict} to \texttt{NoGap}, return an empty \texttt{gap\_types} list, and state in the rationale that the active requirement is established. \\

\addlinespace[0.5em]
\textbf{Input Fields:} \\
Accumulated Reasoning Context $H_t$: \{history\} \\
Active Structural Requirement: \{active\_constraint\} \\
Current Execution: \{current\_execution\} \\
Contrastive Reference: \{contrastive\_reference\_or\_null\} \\

\addlinespace[0.5em]
\textbf{Output Format (JSON Only):} \\
\{ \\
\hspace{1em} "verdict": "NoGap | Gap", \\
\hspace{1em} "gap\_types": ["Intent | Query | Evidence | Answer"], \\
\hspace{1em} "rationale": "A concise explanation of whether and why the execution establishes the active requirement." \\
\} \\

\addlinespace[0.5em]
\textbf{Instruction (Strict):} Output ONLY a valid JSON object that matches the schema. Do not include explanations, markdown formatting, or any text outside the JSON object. \\
\bottomrule
\end{tabularx}
\caption{Prompt for structure-aligned execution diagnosis.}
\label{tab:execution_diagnosis_prompt}
\endgroup
\end{table*}

\begin{table*}[t]
\centering
\begingroup
\small
\setlength{\tabcolsep}{6pt}
\renewcommand{\arraystretch}{1.05}
\begin{tabularx}{\textwidth}{X}
\toprule
\textbf{Feedback-Guided Execution Update Prompt} \\
\midrule

\textbf{Role Description:} \\
You are the Feedback-Guided Execution Update Agent in HopAlign.
Given the accumulated reasoning context, active structural requirement, current execution, and diagnosis, derive concise feedback and select the earliest operation that must be revised at the current hop. \\

\addlinespace[0.5em]
\textbf{Goals:} \\
1. Preserve the resolved entities and intermediate answers recorded in the accumulated reasoning context. \\
2. Use the diagnosed gap types and rationale to select the earliest operation that must be revised. \\
3. Return a primary action and the intent--query state needed to execute that revision. \\

\addlinespace[0.5em]
\textbf{Available Actions:} \\
- \texttt{rewrite\_query}: revise the reasoning intent and executable query. \\
- \texttt{expand\_evidence}: retain the intent and query and inspect later-ranked passages. \\
- \texttt{reextract\_answer}: retain the intent, query, and evidence and extract the answer again. \\

\addlinespace[0.5em]
\textbf{Rules:} \\
- The update prompt is called only when the diagnosis verdict is \texttt{Gap}. \\
- Choose the primary action for the earliest affected component; the execution agent re-executes downstream operations required by that action. \\
- Preserve resolved entities from the accumulated reasoning context. \\
- Do not introduce unsupported facts or answers. \\
- Revise the intent and query only when required by the selected action. \\

\addlinespace[0.5em]
\textbf{Input Fields:} \\
Accumulated Reasoning Context $H_t$: \{history\} \\
Active Structural Requirement: \{active\_constraint\} \\
Current Execution: \{current\_execution\} \\
Diagnosis: \{diagnosis\} \\

\addlinespace[0.5em]
\textbf{Output Format (JSON Only):} \\
\{ \\
\hspace{1em} "feedback": "A concise revision direction grounded in the diagnosis and active requirement.", \\
\hspace{1em} "primary\_action": "rewrite\_query | expand\_evidence | reextract\_answer", \\
\hspace{1em} "intent": "The revised reasoning intent.", \\
\hspace{1em} "query": "The revised executable query." \\
\} \\

\addlinespace[0.5em]
\textbf{Instruction (Strict):} Output ONLY a valid JSON object that matches the schema. Do not include explanations, markdown formatting, or any text outside the JSON object. \\
\bottomrule
\end{tabularx}
\caption{Prompt for converting the diagnosis into textual feedback and an executable update action. The execution agent invokes retrieval when the selected action requires a new tool observation.}
\label{tab:execution_update_prompt}
\endgroup
\end{table*}

\begin{table*}[t]
\centering
\begingroup
\small
\setlength{\tabcolsep}{6pt}
\renewcommand{\arraystretch}{1.05}
\begin{tabularx}{\textwidth}{X}
\toprule
\textbf{Answer Re-Extraction Prompt} \\
\midrule

\textbf{Role Description:} \\
Re-extract the intermediate answer requested by the executable query from the supplied verbatim evidence spans. \\

\addlinespace[0.5em]
\textbf{Rules:} \\
- Use no external or parametric knowledge. \\
- Return \texttt{null} when the evidence does not establish the relation requested by the query. \\

\addlinespace[0.5em]
\textbf{Input Fields:} \\
Executable Query: \{query\} \\
Supporting Evidence: \{evidence\} \\

\addlinespace[0.5em]
\textbf{Output Format (JSON Only):} \\
\{ \\
\hspace{1em} "answer": "The evidence-supported intermediate answer, or null." \\
\} \\

\addlinespace[0.5em]
\textbf{Instruction (Strict):} Output ONLY a valid JSON object with the \texttt{answer} field. \\
\bottomrule
\end{tabularx}
\caption{Prompt used when the diagnosed gap concerns answer extraction while the query and evidence remain unchanged.}
\label{tab:answer_reextraction_prompt}
\endgroup
\end{table*}

\begin{table*}[t]
\centering
\begingroup
\small
\setlength{\tabcolsep}{6pt}
\renewcommand{\arraystretch}{1.05}
\begin{tabularx}{\textwidth}{X}
\toprule
\textbf{Semantic Accuracy Judge Prompt} \\
\midrule

\textbf{Role Description:} \\
You are the fixed Semantic Accuracy judge for multi-hop question answering.
Given an original question, a reference answer, and a prediction, determine whether the prediction provides a semantically correct answer to the question. \\

\addlinespace[0.5em]
\textbf{Goals:} \\
1. Judge correctness with respect to the meaning of the reference answer in the context of the original question. \\
2. Accept semantically equivalent aliases, paraphrases, and answer forms that identify the same answer. \\
3. Reject predictions that are incorrect, incomplete, overly general, contradictory, or answer a different relation. \\

\addlinespace[0.5em]
\textbf{Rules:} \\
- Compare the prediction and reference answer in the context of the original question. \\
- Do not require exact string overlap when the two answers are semantically equivalent. \\
- A prediction with a correct entity but an incorrect relation, qualifier, time, or value is incorrect. \\
- A prediction that omits a required part of a multi-part answer is incorrect. \\
- If the prediction contains incompatible or contradictory answers, judge it as incorrect. \\
- If you are uncertain, judge it as incorrect. \\

\addlinespace[0.5em]
\textbf{Input Fields:} \\
Question: \{question\} \\
Reference Answer: \{reference\_answer\} \\
Prediction: \{prediction\} \\

\addlinespace[0.5em]
\textbf{Output Format (JSON Only):} \\
\{ \\
\hspace{1em} "correctness": "yes" \\
\} \\
or \\
\{ \\
\hspace{1em} "correctness": "no" \\
\} \\

\addlinespace[0.5em]
\textbf{Instruction (Strict):} Output ONLY a valid JSON object with the \texttt{correctness} field. Do not include explanations, markdown formatting, or any additional text. \\
\bottomrule
\end{tabularx}
\caption{Prompt for Semantic Accuracy evaluation.}
\label{tab:semantic_accuracy_prompt}
\endgroup
\end{table*}

\begin{table*}[t]
\centering
\begingroup
\small
\setlength{\tabcolsep}{6pt}
\renewcommand{\arraystretch}{1.05}
\begin{tabularx}{\textwidth}{X}
\toprule
\textbf{Query Alignment Judge Prompt} \\
\midrule

\textbf{Role Description:} \\
You are the Query Alignment judge for multi-hop question answering.
Given a gold sub-question and a predicted executable query, determine whether the predicted query requests the information required to answer the gold sub-question. \\

\addlinespace[0.5em]
\textbf{Goals:} \\
1. Determine whether the predicted query preserves the target relation, entity, and required qualifier of the gold sub-question. \\
2. Accept paraphrases and alternative query formulations that request the same information. \\
3. Reject queries that target a different relation, entity, time, attribute, or reasoning step. \\

\addlinespace[0.5em]
\textbf{Rules:} \\
- Judge information need rather than exact lexical overlap. \\
- The predicted query must request one reasoning step that is sufficient to answer the gold sub-question. \\
- A query that is topically related but omits or changes a required relation or qualifier is not aligned. \\
- A query that combines multiple unresolved reasoning steps is not aligned. \\
- If you are uncertain, judge it as not aligned. \\

\addlinespace[0.5em]
\textbf{Input Fields:} \\
Gold Sub-question: \{gold\_subquestion\} \\
Predicted Query: \{predicted\_query\} \\

\addlinespace[0.5em]
\textbf{Output Format (JSON Only):} \\
\{ \\
\hspace{1em} "alignment": "yes" \\
\} \\
or \\
\{ \\
\hspace{1em} "alignment": "no" \\
\} \\

\addlinespace[0.5em]
\textbf{Instruction (Strict):} Output ONLY a valid JSON object with the \texttt{alignment} field. Do not include explanations, markdown formatting, or any additional text. \\
\bottomrule
\end{tabularx}
\caption{Prompt for query-alignment evaluation.}
\label{tab:query_alignment_prompt}
\endgroup
\end{table*}

\begin{table*}[t]
\centering
\begingroup
\small
\setlength{\tabcolsep}{6pt}
\renewcommand{\arraystretch}{1.05}
\begin{tabularx}{\textwidth}{X}
\toprule
\textbf{Evidence Support Judge Prompt} \\
\midrule

\textbf{Role Description:} \\
You are the Evidence Support judge for multi-hop question answering.
Given a gold sub-question, its gold intermediate answer, and candidate evidence, determine whether the evidence is sufficient to derive the gold intermediate answer for that sub-question. \\

\addlinespace[0.5em]
\textbf{Goals:} \\
1. Determine whether the candidate evidence establishes the relation requested by the gold sub-question. \\
2. Accept evidence that supports the gold intermediate answer through explicit statements or directly composable facts. \\
3. Reject evidence that is only topically related, incomplete, contradictory, or insufficient to derive the gold intermediate answer. \\

\addlinespace[0.5em]
\textbf{Rules:} \\
- Judge only the provided evidence; do not use external knowledge. \\
- The evidence must support both the target relation in the gold sub-question and the gold intermediate answer. \\
- Mentions of the answer entity without support for the required relation are insufficient. \\
- Minor surface differences, aliases, and coreferential expressions are acceptable when the support is unambiguous. \\
- Contradictory evidence, or evidence that leaves a required relation or qualifier unresolved, is not sufficient. \\
- If you are uncertain, judge the evidence as unsupported. \\

\addlinespace[0.5em]
\textbf{Input Fields:} \\
Gold Sub-question: \{gold\_subquestion\} \\
Gold Intermediate Answer: \{gold\_intermediate\_answer\} \\
Candidate Evidence: \{candidate\_evidence\} \\

\addlinespace[0.5em]
\textbf{Output Format (JSON Only):} \\
\{ \\
\hspace{1em} "support": "yes" \\
\} \\
or \\
\{ \\
\hspace{1em} "support": "no" \\
\} \\

\addlinespace[0.5em]
\textbf{Instruction (Strict):} Output ONLY a valid JSON object with the \texttt{support} field. Do not include explanations, markdown formatting, or any additional text. \\
\bottomrule
\end{tabularx}
\caption{Prompt for evidence-support evaluation.}
\label{tab:evidence_support_prompt}
\endgroup
\end{table*}

\begin{table*}[t]
\centering
\begingroup
\small
\setlength{\tabcolsep}{6pt}
\renewcommand{\arraystretch}{1.05}
\begin{tabularx}{\textwidth}{X}
\toprule
\textbf{Local Validity Judge Prompt} \\
\midrule

\textbf{Role Description:} \\
Given an accumulated reasoning context and one intermediate execution, determine whether the execution is locally valid without considering any structural requirement or later reasoning step. \\

\textbf{Criteria:} \\
1. The executable query is coherent given the accumulated reasoning context. \\
2. The selected evidence supports the intermediate answer. \\
3. The intermediate answer addresses the executable query. \\

\textbf{Input Fields:} \\
Accumulated Reasoning Context $H_t$: \{history\} \\
Current Execution: \{current\_execution\} \\

\textbf{Output Format (JSON Only):} \\
\{ "local\_validity": "yes | no" \} \\

\addlinespace[0.75em]
\midrule
\textbf{Requirement Satisfaction Judge Prompt} \\
\midrule

\textbf{Role Description:} \\
Given an accumulated reasoning context, a gold-derived structural requirement for the current position, and one intermediate execution, determine whether the execution establishes the relation and target specified by that requirement. \\

\textbf{Criteria:} \\
1. The intent and executable query address the required relation. \\
2. The evidence supports that relation for the prerequisite values. \\
3. The intermediate answer provides a supported value for the target slot. \\

\textbf{Input Fields:} \\
Accumulated Reasoning Context $H_t$: \{history\} \\
Gold-Derived Structural Requirement: \{gold\_requirement\} \\
Current Execution: \{current\_execution\} \\

\textbf{Output Format (JSON Only):} \\
\{ "requirement\_satisfaction": "yes | no" \} \\

\addlinespace[0.5em]
\textbf{Instruction (Strict):} Output only the specified JSON object. Do not include explanations, markdown formatting, or additional text. \\
\bottomrule
\end{tabularx}
\caption{Prompts for the two independent judgments used in execution-gap analysis. The local-validity prompt receives only the reasoning context and execution, without the gold-derived structural requirement.}
\label{tab:execution_gap_judge_prompts}
\endgroup
\end{table*}

\begin{table*}[t]
\centering
\begingroup
\small
\setlength{\tabcolsep}{6pt}
\renewcommand{\arraystretch}{1.05}
\begin{tabularx}{\textwidth}{X}
\toprule
\textbf{Trajectory Prompt Control} \\
\midrule

\textbf{Role Description:} \\
You produce the next structured execution for multi-hop question answering.
Given $H_t$ and the active structural requirement, generate one reasoning intent and executable query for the next execution. \\

\addlinespace[0.5em]
\textbf{Goals:} \\
1. Address the relation and target slot specified by the active structural requirement. \\
2. Preserve resolved entities and intermediate answers from the accumulated reasoning context. \\
3. Return the intent and retrieval query for one next execution rather than a complete trajectory. \\

\addlinespace[0.5em]
\textbf{Rules:} \\
- Produce one next execution rather than a complete trajectory. \\
- Generate one executable natural-language query for the required relation. \\
- Do not introduce facts or entities that conflict with the accumulated reasoning context. \\

\addlinespace[0.5em]
\textbf{Input Fields:} \\
Accumulated Reasoning Context $H_t$: \{history\} \\
Active Structural Requirement: \{active\_constraint\} \\

\addlinespace[0.5em]
\textbf{Output Format (JSON Only):} \\
\{ \\
\hspace{1em} "intent": "next reasoning goal", \\
\hspace{1em} "query": "executable natural-language query" \\
\} \\

\addlinespace[0.5em]
\textbf{Instruction (Strict):} Output ONLY a valid JSON object with \texttt{intent} and \texttt{query}. Do not include explanations, markdown formatting, or any text outside the JSON object. \\
\bottomrule
\end{tabularx}
\caption{Prompt for the trajectory-prompt control using the shared retrieval tool and evidence-grounded extraction.}
\label{tab:trajectory_prompt_control}
\endgroup
\end{table*}

\end{document}